%% file: main.tex
\PassOptionsToPackage{table,dvipsnames}{xcolor}   
\PassOptionsToPackage{sort&compress}{natbib}       
\PassOptionsToPackage{hyphens}{url}                
\documentclass[twocolumn]{viu}

\usepackage{amsmath}
\usepackage{amssymb}
\usepackage{tabularx}
\usepackage{makecell}
\usepackage{pifont}
\usepackage{enumitem}
\renewcommand{\topfraction}{0.9}

\renewcommand{\textfraction}{0.08}

\setcitestyle{numbers,square,comma}
\hypersetup{breaklinks}

\makeatletter
\renewcommand{\maketitle}{
\twocolumn[%
  \mymaketitle
  \vskip 0.04cm  
  \input{figures/headline_figure}  
  \vskip 0.3cm
]
}
\makeatother

\newcommand{\myparagraph}[1]{\vspace{1pt}\noindent{\bf{#1}}~~}


\titlespacing*{\section}{0pt}{3.5ex plus 1ex minus .2ex}{2.3ex}

\title{AVANT:\\ Agentic Audio-Video Editing with Attention Control}

\author[1]{Wen Zhang}
\author[1]{Jiacong Xu}
\author[1]{Dingqiang Ye}
\author[1]{Vishal M. Patel}
\affiliation[1]{Johns Hopkins University}

\date{\sffamily\today}
\metadata[Project Page]{\sffamily \url{https://kkwenz.github.io/AVANT/}}

\input{sections/0_abstract}

\begin{document}
\maketitle
\input{sections/1_intro}
\input{sections/2_related_work}
\input{sections/3_method}

\input{sections/4_experiments}

\input{sections/5_conclusion}

\bibliographystyle{ieeenat_fullname}
\bibliography{main}

\input{sections/6_suppl}

\end{document}

%% file: figures/headline_figure.tex
\centering
\includegraphics[width=\textwidth]{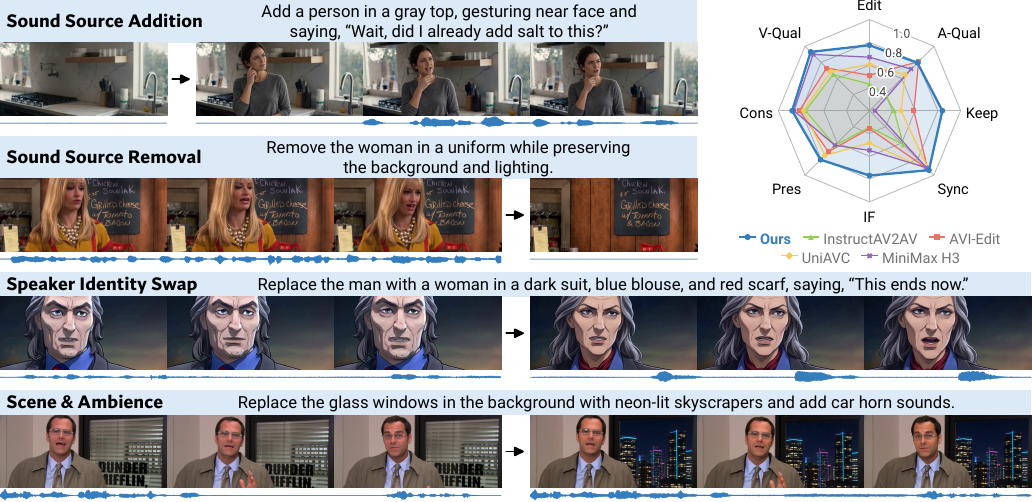}
\captionsetup{hypcap=false, skip=2pt}
\captionof{figure}{\textbf{AVANT} enables versatile, precise joint audio-video editing across diverse tasks, scenes, and visual styles. It outperforms state-of-the-art methods in editing accuracy, content preservation, and perceptual quality with
strong audiovisual consistency. Four representative examples demonstrate its ability to accurately add, remove, and modify visual and auditory content
at both local and global levels.}
\captionsetup{hypcap=true}
\label{fig:teaser}

%% file: sections/0_abstract.tex
\abstract{%
Visual and auditory information are closely intertwined in videos, making joint audio-video editing essential for coherent multimodal content manipulation. However, existing research has largely focused on video-only editing, while joint editing methods often require costly training on large-scale paired data. Pretrained audio-video generation models offer a promising foundation, but adapting them to precise, content-preserving editing remains challenging. 
In this work, we propose \textbf{AVANT}, a training-free agentic framework for instruction-guided joint audio-video editing. AVANT translates complex instructions into executable editing plans and adaptively orchestrates specialized perception and editing tools. At its core, task-adaptive attention control selectively modulates the self-attention of the pretrained audio-video generator across task-specific denoising stages, enabling precise modifications while preserving non-target content. We further introduce \textbf{AVANT-Bench}, a benchmark covering diverse editing tasks with an emphasis on joint editing, together with a unified multi-dimensional evaluation protocol. 
Extensive experiments demonstrate that AVANT consistently outperforms prior methods in editing accuracy, content preservation, and perceptual quality while maintaining strong cross-modal consistency, highlighting the potential of pretrained generative models for flexible, controllable, and training-free joint editing.
}

%% file: sections/1_intro.tex
\section{Introduction}
\label{intro}
\vspace{-1.8pt}  
Video editing aims to modify video content according to user instructions while preserving non-target content and temporal coherence, playing an essential role in filmmaking, video post-production, and digital content creation~\citep{bar2022text2live, ICLR2024_06927412, molad2023dreamix}. Although generative models have enabled increasingly diverse, flexible, and high-quality editing~\citep{QI_2023_ICCV,  Liu_2024_CVPR, Zhu_2025_CVPR}, most existing methods treat editing as a video-only problem~\citep{yu2026auroraunifiedvideoediting, Mai_2026_CVPR, Jiang_2025_ICCV, Yu_2025_ICCV}, without explicitly considering the accompanying audio. This motivates joint audio-video editing, which modifies visual and auditory content in a coordinated manner while maintaining audiovisual consistency.

To address this need, recent studies~\citep{weng2026audio, liang2026spongebob, zheng2026instructav2av} have explored joint audio-video editing. However, editing instructions often leave changes in one modality implicit~\citep{ICLR2024_f0e91b13, Ji_2025_ICCV}, while heterogeneous editing requests demand different tools and control strategies~\citep{wen2026avecompass}.
Existing methods fall short in three respects. First, fixed pipelines support only limited editing operations and adapt poorly to diverse editing requests~\citep{xu2025schrodingeraudiovisualeditorobjectlevel, Zheng_2026_CVPR, fu2025objectavedit}. Second, many approaches rely on extensive, costly paired audiovisual training data~\citep{chen2026javedit, pham2026uniavc, huang2026jova}. Third, achieving accurate editing while preserving non-target content and cross-modal consistency remains challenging~\citep{lin2026aved, wen2026avecompass, yuan2026editsyncunifiedendtoend}. These limitations highlight the need for an adaptive, training-free editing framework with precise control and content preservation.

Large language models (LLMs) have shown strong capabilities in instruction understanding, reasoning, and tool use~\citep{yao2023iclr-react, NEURIPS2023_d842425e}. Building on these strengths, LLM-driven agentic systems enable adaptive planning and coordination of specialized tools, providing flexible workflows for heterogeneous tasks~\citep{NEURIPS2024_e7c78602, Liang_2026_CVPR, Gupta_2023_CVPR}. This paradigm is a natural fit for joint audio-video editing, which requires recognizing the cross-modal relations implied by an instruction and tailoring the workflow~\citep{zhou-etal-2026-videoagent}. LLM-driven agents thus represent a promising yet underexplored direction for this task.

Pretrained general-purpose audiovisual generative models, such as MiniMax H3~\citep{minimaxh3} and Seedance~\citep{seedance2026seedance20advancingvideo, seedance25}, jointly model visual and auditory content within a unified architecture~\citep{zhao2025uniform, low2025ovi}, providing a generative backbone with inherent audiovisual consistency. Although these models support editing through text prompts and reference inputs, such conditions offer only coarse control over the editing process~\citep{pondaven2025video, meral2026motionflow}. In contrast, attention control manipulates attention maps during inference~\citep{hertz2022prompt, Guo_2024_CVPR, Ceylan_2023_ICCV}, enabling precise, localized, and training-free editing. Since modern audiovisual generative models share similar attention mechanisms and denoising processes~\citep{Shen_2025_ICCV, ICLR2026_e11afe29, meral2026motionflow, chen2026contextflow}, attention control can naturally be extended to fine-grained joint editing. To date, how to effectively apply attention control to joint audio-video editing remains an open question.

In this work, we propose \textbf{AVANT} (\underline{\textbf{A}}gentic \underline{\textbf{V}}ideo-\underline{\textbf{A}}udio Editing with Atte\underline{\textbf{N}}tion Con\underline{\textbf{T}}rol), a training-free framework that couples agentic orchestration with attention control for versatile audio-video editing. Specifically, the agent interprets editing instructions, plans the workflow, and orchestrates specialized tools, while stage-wise control over self-attention steers the pretrained audiovisual model toward precise edits that preserve unedited content.
To enable systematic evaluation, we introduce \textbf{AVANT-Bench}, which covers $16$ audio-only, video-only, and joint editing tasks.
Our main contributions are summarized as follows:
\begin{itemize}
    \item To the best of our knowledge, AVANT is the first fully training-free agentic framework for joint audio-video editing, unifying heterogeneous audio, video, and joint editing tasks within a single system through multimodal understanding, adaptive planning, and tool orchestration.
    \item We develop an attention control mechanism that selectively modulates self-attention within a task-dependent window of denoising steps, operating on the representations of pretrained audiovisual models at inference time.
    \item We build AVANT-Bench, a benchmark spanning a range of editing tasks across both modalities, with a multi-dimensional evaluation protocol of $8$ metrics combining conventional measures with MLLM-based judgment.
    \item Experiments on AVANT-Bench and existing benchmarks show that AVANT consistently outperforms prior methods in both joint audio-video and video-only editing.
\end{itemize}

\begin{figure*}[t]
    \centering
    \includegraphics[width=\linewidth]{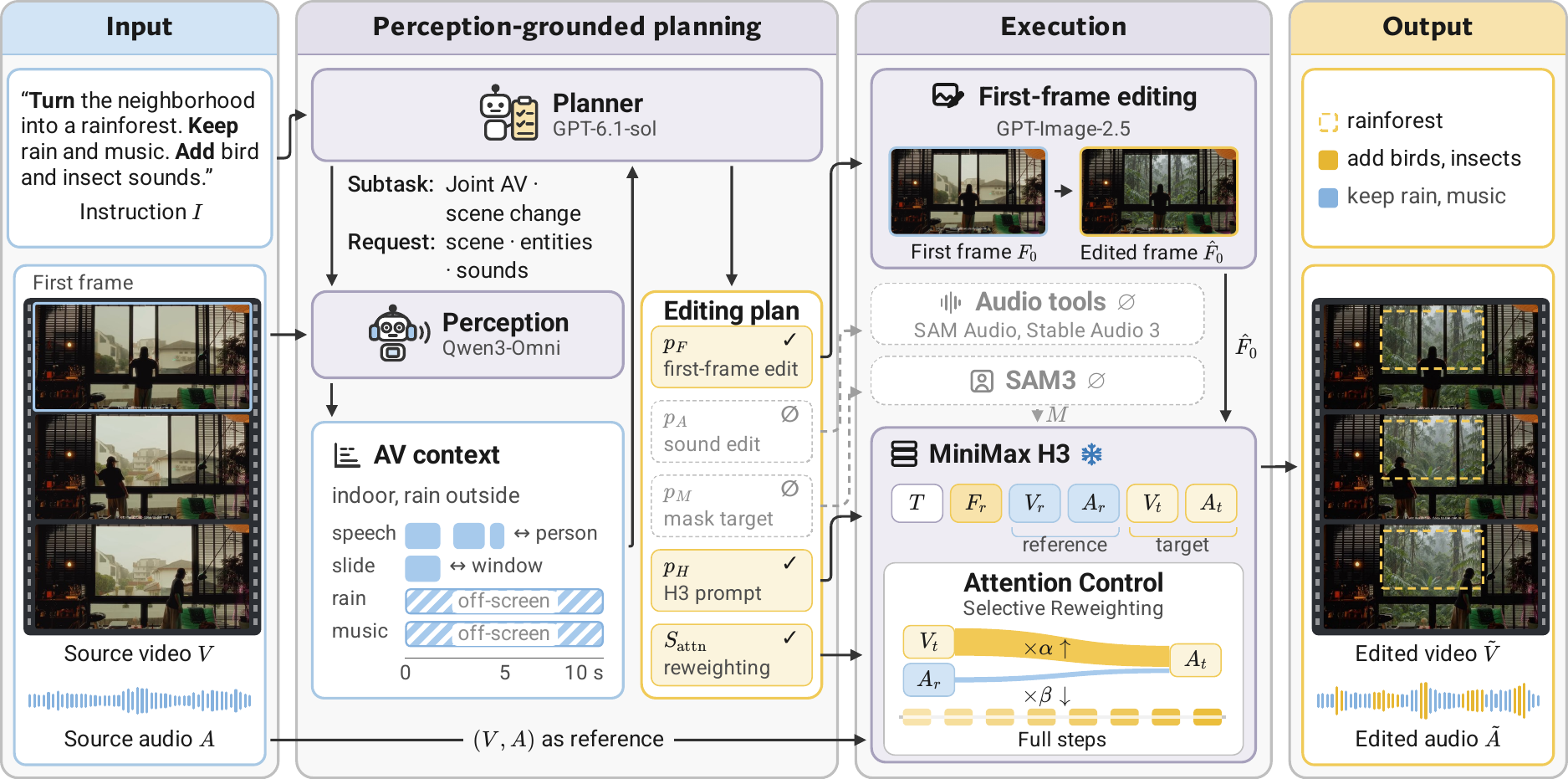}
    \caption{\textbf{Overview of the AVANT pipeline.} The illustrated workflow demonstrates video and joint audio-video editing. The planner queries multimodal perception, formulates an editing plan, and selects a task-dependent execution path by adaptively orchestrating specialized tools and attention-control strategies, yielding precise audiovisual edits that preserve non-target content and cross-modal coherence.}
    \vspace{-4mm}
    \label{fig:pipeline}
\end{figure*}

%% file: sections/2_related_work.tex
\section{Related Works}

\myparagraph{Video and Audio-Video Editing.} 
Training-based methods either fine-tune pretrained models on individual videos~\cite{Wu_2023_ICCV} or learn an instruction-conditioned editor from synthesized paired data~\cite{brooks2023instructpix2pix, qin2024instructvid2vid}. Recent unified editors~\cite{Jiang_2025_ICCV, yu2026auroraunifiedvideoediting} scale this approach to video backbones~\cite{kong2024hunyuanvideo, wan2025wan, yang2025cogvideox, polyak2024movie}, supporting diverse, temporally consistent edits. Alternatively, training-free methods invert the source video and manipulate the features or attention of a pretrained diffusion model during regeneration~\cite{QI_2023_ICCV, Ceylan_2023_ICCV, Liu_2024_CVPR}. Despite their differences, both primarily focus on visual editing, motivating research into joint audio-video editing. 
Cascaded methods edit video before generating audio conditioned on the edited result~\cite{ishii2025coherent}, so the two streams are aligned only post hoc. Object-AVEdit~\cite{fu2025objectavedit} and AVI-Edit~\cite{Zheng_2026_CVPR} couple the two modalities more tightly at the object or instance level, at the cost of a purpose-trained audio model or user-provided masks. End-to-end models~\cite{zheng2026instructav2av, chen2026javedit, pham2026uniavc, huang2026jova, xu2025schrodingeraudiovisualeditorobjectlevel} instead learn joint editing from paired audio-video data, whose construction cost and limited coverage constrain the diversity of supported edits.

\vspace{2px}
\vspace{1pt}\noindent{\bf{Attention Control for Generative Editing.}}\hfill\break
Attention control manipulates pretrained diffusion models' attention maps during inference. Prompt-to-Prompt~\cite{hertz2022prompt} replaces cross-attention maps to steer semantic changes, while subsequent methods inject source self-attention features to preserve structure and appearance~\cite{Cao_2023_ICCV, tumanyan2023plug}. Video editing methods extend this mechanism across frames to maintain temporal coherence~\cite{QI_2023_ICCV, Ceylan_2023_ICCV, Liu_2024_CVPR, yin2025consistedit}. Joint audio-video generation models further use cross-modal attention for audiovisual alignment~\cite{ruan2023mm, hacohen2026ltx, zhang2026uniavgen}. Existing editors use learned modules rather than inference-time control~\cite{zheng2026instructav2av}. The layers and denoising steps at which attention is injected govern the trade-off between source fidelity and editability~\cite{hertz2022prompt, tumanyan2023plug}, and the suitable configuration differs across editing tasks.

\myparagraph{Agentic Visual Editing.} 
Early visual agents invoked external vision experts for question answering and reasoning~\cite{wu2023visual, shen2023hugginggpt, Gupta_2023_CVPR, Suris_2023_ICCV}. Building on this design, image editing agents decompose a complex instruction into sub-edits, select a tool for each, and verify the intermediate results for self-correction~\cite{NEURIPS2024_e7c78602, gupta2025costaastcostsensitivetoolpathagent, liang2025llm, zeng2026mira}. Video agents further plan around temporal structure and long-range consistency~\cite{zhou-etal-2026-videoagent, wang2024lave}. 
Agentic frameworks have proven effective in visual editing, but their use in joint audio-video editing remains confined to auxiliary roles. Their applications primarily involve curating training data~\cite{chen2026javedit} or preparing audio conditions for subsequent video editing~\cite{Zheng_2026_CVPR}, rather than planning the edit across both modalities.

\begin{figure*}[t]
    \centering
    \includegraphics[width=\linewidth]{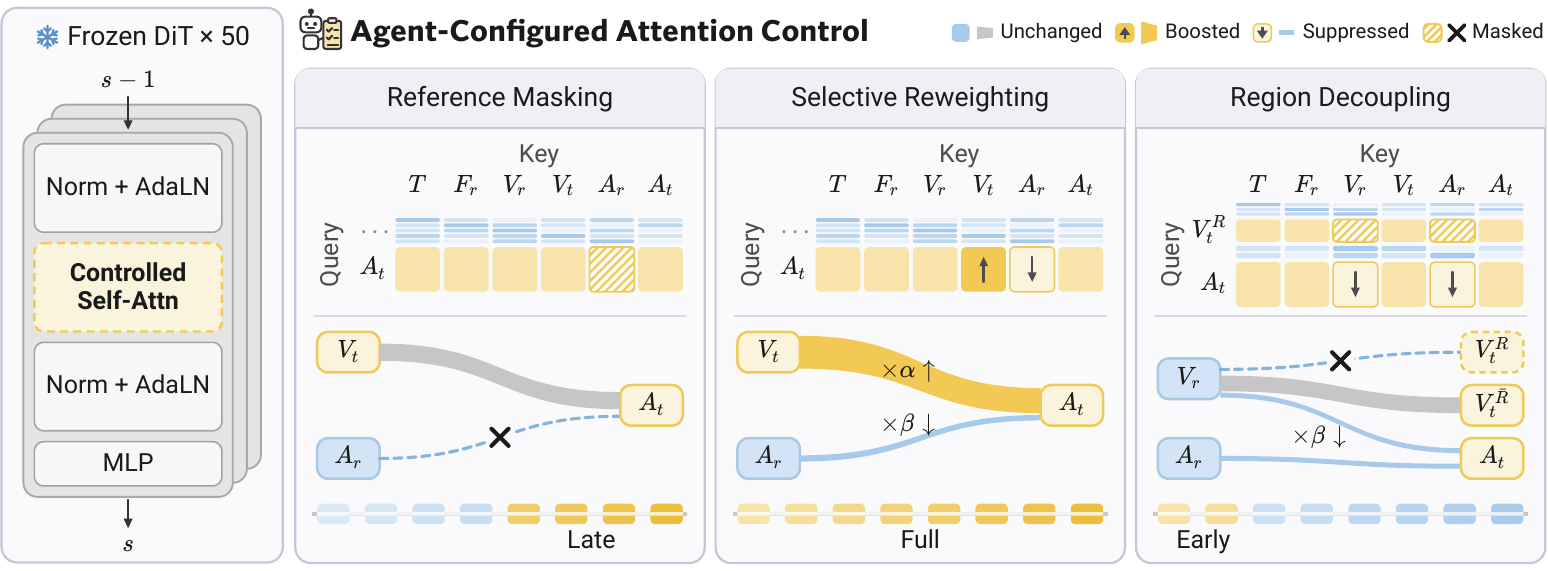}
    \caption{\textbf{Attention control mechanism.} A bias on the joint self-attention logits rescales only the target-query rows, without modifying the model. Reference Masking blocks target-to-reference audio attention, Selective Reweighting rebalances attention weights to focus generation on the edited content, and Region Decoupling detaches only the editing region from the reference. Applied within a step window, such lightweight control lets the base model follow edits it otherwise ignores while keeping unedited content intact.}
    \vspace{-4mm}
    \label{fig:attention_control}
\end{figure*}

%% file: sections/3_method.tex
\section{AVANT}

As illustrated in Fig.~\ref{fig:pipeline}, AVANT is an agentic framework for instruction-guided audio-video editing built upon a joint audio-video generation model. A planner first categorizes each instruction into an editing task and then, conditioned on the context extracted by a multimodal perception model, configures the editing tools and the generator. Within the generator, attention control modulates the information flow from source to target, enabling the instructed edits while preserving the remaining content. We describe the agentic pipeline in Sec.~\ref{method:agentic_pipeline} and attention control in Sec.~\ref{method:attention_control}. Implementation details are in Appendix~\ref{sup:implement}.

\subsection{Agentic Pipeline}
\label{method:agentic_pipeline}
Given a source video $V$, its audio $A$, and an editing instruction $I$, our goal is to produce an edited pair $(\tilde V,\tilde A)$. We consider three task categories, namely video-only, audio-only, and joint audio-video (AV) editing. The pipeline consists of a planner $\mathcal P_{\mathrm{plan}}$, instantiated with GPT-6.1-sol~\citep{openai2026gpt61sol}, a perception model $\mathcal P_{\mathrm{perc}}$, instantiated with Qwen3-Omni~\citep{xu2025qwen3omnitechnicalreport}, and a set of editing tools. It proceeds in two stages, perception-grounded planning followed by execution.

\myparagraph{Perception and Planning.}
Based on $I$ and the first frame $F_0$, the planner first assigns $I$ to an editing task $k$ from the taxonomy in Sec.~\ref{sec:benchmark}. To ground the plan beyond the first frame, it also formulates a perception request $p_C$. The perception model then answers $p_C$ over the full video and audio and returns a structured, timestamped context $C$ that describes the scene, the speech, and the correspondence between visible entities and the sounds they produce:
\begin{equation}
(k,p_C)=\mathcal P_{\mathrm{plan}}^{(1)}(I,F_0),\qquad
C=\mathcal P_{\mathrm{perc}}(V,A,p_C).
\end{equation}
The full schema of $C$ is given in Appendix~\ref{sup:perception}. Conditioned on the task and this context, the planner is invoked a second time to produce an editing plan,
\begin{equation}
E=\mathcal P_{\mathrm{plan}}^{(2)}(I,F_0,k,C)=(p_H,\,p_F,\,p_M,\,p_A,\,S_{\mathrm{attn}}),
\end{equation}
where $p_H$ is a structured prompt for MiniMax H3~\citep{minimaxh3} (detailed in Appendix~\ref{sup:prompt}), $p_F$ the first-frame editing instruction, $p_M$ the segmentation prompt, $p_A$ the audio-tool instruction, and $S_{\mathrm{attn}}$ attention-control configuration (Sec.~\ref{method:attention_control}). The planner selects the components required by task $k$ and sets the rest to $\varnothing$. Appendix~\ref{sup:planner_acc} reports the planner's task classification accuracy, while Table~\ref{tab:routing} in Appendix~\ref{sup:routing} summarizes task-specific tool routing.

\myparagraph{Execution.}
MiniMax H3 ($G_{\mathrm{H3}}$) performs video-only and joint AV edits, taking the source video and audio as reference streams. The planner combines two complementary mechanisms, first-frame guidance and attention control, depending on the task. For first-frame guidance~\citep{ku2024anyv2vtuningfreeframeworkvideotovideo, ouyang2024i2vedit}, GPT-Image-2.5~\citep{openai2026gptimage25} edits $F_0$ into $\hat F_0$ following $p_F$, providing a keyframe that specifies the target appearance and composition. However, for attributes that a single frame cannot specify, such as motion and sound, the reference streams re-inject the source at every denoising step and pull the output back toward it. Attention control, configured by $S_{\mathrm{attn}}$, suppresses this conflicting source information.
Static visual edits that keep the source motion and sound, such as appearance, object, scene, and style changes, use first-frame guidance alone. Coupled audio-visual edits use both first-frame guidance and attention control, while motion edits rely solely on attention control, as a single frame cannot specify temporal changes. SAM3~\citep{carion2026sam} produces target masks $M$ following $p_M$ to restrict the control to the relevant regions. The edited output is generated as:
\begin{equation}
(\tilde V,\tilde A)= G_{\mathrm{H3}}\big(V,A,p_H,\hat F_0;\,S_{\mathrm{attn}},M\big),
\end{equation}
where $\hat F_0=F_0$ when $p_F=\varnothing$, and the original audio $A$ replaces $\tilde A$ for video-only edits.

Audio-only edits bypass $G_{\mathrm{H3}}$ and directly modify $A$ following $p_A$, leaving $V$ unchanged. SAM Audio~\citep{shi2025samaudiosegmentaudio} removes target sounds, while Stable Audio 3~\citep{evans2026stableaudio3} generates new sounds for mixing into the source audio. Further details are provided in Appendix~\ref{sup:audio}.

\begin{figure*}[t]
    \centering
    \includegraphics[width=\linewidth]{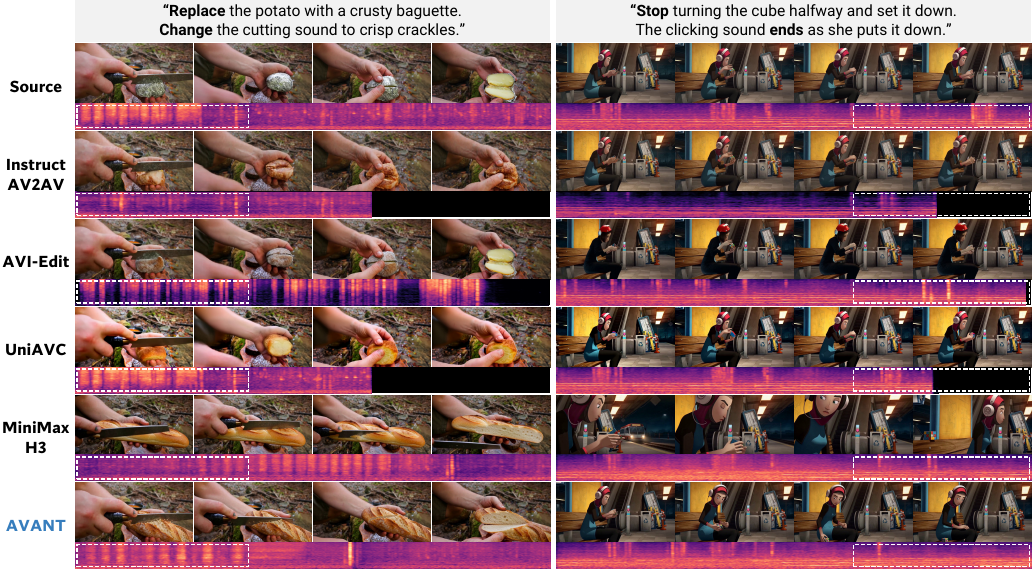}
    \caption{\textbf{Qualitative comparison on joint audio-video editing.} Highlighted spectrogram regions mark the audio targeted by the instruction. AVANT follows the instruction faithfully in both modalities, with edits less constrained by the source content.}
    \vspace{-4mm}
    \label{fig:baseline}
\end{figure*}

\input{tables/task_taxonomy}
\subsection{Attention Control}
\label{method:attention_control}
\myparagraph{Preliminary.}
We build on the Reference-to-Audio-Video (Ref2VA) editing mode of MiniMax H3, a flow-matching diffusion transformer (DiT), whose architecture is summarized in Appendix~\ref{sup:minimax}. The inputs are encoded into a joint token sequence $X = [T, F_r, V_r, A_r, V_t, A_t]$. Here, $T$ denotes text tokens, $F_r$ the first-frame condition from $F_0$ or $\hat F_0$, $(V_r, A_r)$ the reference video-audio tokens from $(V, A)$, and $(V_t, A_t)$ the target tokens decoded into $(\tilde V,\tilde A)$. The target tokens are denoised from random noise, whereas the reference tokens stay noise-free. Each of the 50 DiT blocks applies joint self-attention over all $N$ tokens, with queries $Q^{(l,s)}$ and keys $K^{(l,s)}$ at block $l$ and denoising step $s$.

\input{tables/baselines}
\input{tables/javedit}
\myparagraph{Attention Bias.} In practice, the text instruction and the first-frame condition suffice for most visual edits. But two cases remain difficult (Appendix~\ref{sup:minimax_limitation}). Motion edits retain the source motion, which a single frame cannot override. Complex, visually focused instructions leave the audio unedited. Both arise because the target tokens can freely attend to the noise-free reference tokens and thus inherit the source motion, content, and audio. Attention control therefore modulates this reference-to-target flow through a bias on the attention logits:
\begin{equation}
\begin{aligned}
\mathrm{Attn}^{(l,s)} &= \operatorname{softmax}\!\left(\frac{Q^{(l,s)}K^{(l,s)\top}}{\sqrt d}+ B^{(s)}\right),
\\
B^{(s)}_{ij} &=
\begin{cases}
\log w_{ij}, & s_{\mathrm{start}}\le s\le s_{\mathrm{end}},\\
0, & \text{otherwise},
\end{cases}
\end{aligned}
\label{eq:attn_bias}
\end{equation}
where $w_{ij}\ge 0$ rescales the attention from query $i$ to key $j$ before normalization, with $w_{ij}=0$ blocking it and $w_{ij}=1$ leaving it unchanged. The bias is applied in all DiT blocks, to target queries only, and
from denoising step $s_{\text{start}}$ to $s_{\text{end}}$, where the
step index $s$ increases from noise to data. We split the first half, where control is most timing-sensitive, into early and middle stages of $25\%$ each, and label the second half as late. The three strategies below differ in $w_{ij}$ and $(s_{\mathrm{start}}, s_{\mathrm{end}})$. The planner selects task-specific strategies (Appendix~\ref{sup:routing}). Motion edits use Region Decoupling, while coupled audio-visual edits use Reference Masking or Selective Reweighting based on whether the reference audio contains content to preserve.

\myparagraph{Reference Masking.}
When no reference audio needs preservation, we block target-to-reference audio attention by setting $w_{ij}=0$ for $(i,j)\in A_t\times A_r$. Hereafter, token groups also denote their index sets, and $\times$ denotes the Cartesian product of query and key sets. Applied only in late denoising steps, this mask encourages the generated audio to follow the edited video (see ablation in Sec.~\ref{sec:ablation}).

\myparagraph{Selective Reweighting.}
When reference audio contains content to preserve, we replace hard masking with soft reweighting, setting $w_{ij}=\alpha>1$ for $(i,j)\in A_t\times V_t$ and $w_{ij}=\beta\in(0,1)$ for $(i,j)\in A_t\times A_r$. This strengthens guidance from the edited video while reducing reference audio influence without discarding it. Reweighting is applied throughout denoising.

\input{figures/steps}
\myparagraph{Region Decoupling.}
Motion editing requires the target region of the input to be regenerated according to the instruction. Regenerating the entire video, however, alters unedited content, as illustrated in Appendix~\ref{sup:minimax_limitation}, so we decouple only the editing region from the reference. Let $V_t^R\subseteq V_t$ denote the target-video tokens within the editing region, obtained by downsampling the SAM3 mask $M$ to the token grid. We set $w_{ij}=0$ for $(i,j)\in V_t^R\times(V_r\cup A_r)$ during early denoising steps, up to $s_{\mathrm{end}}$, when motion is established. The region thus follows the instruction while the rest stays reference-guided, and after $s_{\mathrm{end}}$ the region resumes reference attention to recover appearance details. Audio, in contrast, has no spatial editing region to mask. Over the same early steps, we therefore attenuate the attention from all target-audio tokens to both the video and audio references, setting $w_{ij}=\beta$ for $(i,j)\in A_t\times(V_r\cup A_r)$.
\input{tables/video_only}

%% file: tables/task_taxonomy.tex
\begin{table}[t]
\centering
\caption{\textbf{Task taxonomy of AVANT-Bench.} Under each category name, we list its number of tasks $\times$ clips per task.}
\vspace{-2mm}
\label{tab:task_taxonomy}
\footnotesize
\setlength{\tabcolsep}{3pt}
\begin{tabularx}{\linewidth}{@{}l >{\raggedright\arraybackslash}X@{}}
\toprule
\textbf{Category} & \textbf{Editing Tasks} \\
\midrule
\multirow{2}{*}{\makecell[l]{Video-only \\ $5 \times 15$}}
& Appearance \& Style; Background Replacement; \\
& Silent Object: Addition, Removal, Replacement \\
\addlinespace[3pt]
\multirow{2}{*}{\makecell[l]{Audio-only \\ $3 \times 10$}}
& Off-screen Sound: Addition, Removal; \\
& Voice Conversion \\
\addlinespace[3pt]
\multirow{3}{*}{\makecell[l]{Joint AV \\ $8 \times 20$}}
& Speech Content; Motion; Scene \& Ambience; \\
& Speaker: Identity Swap, Appearance \& Speech; \\
& Sound Source: Addition, Removal, Replacement \\
\midrule
Total & 16 tasks, 265 clips \\
\bottomrule
\end{tabularx}
\vspace{-4mm}
\end{table}

%% file: tables/baselines.tex
\begin{table*}[t]
\centering
\caption{\textbf{Quantitative results on AVANT-Bench.}
Results are averaged across all editing tasks, and higher is better for all metrics ($\uparrow$).
AVANT achieves the best overall performance, following editing instructions more faithfully than existing methods and better preserving unedited content,
with competitive audio quality and synchronization.
Best results are in \textbf{bold} and second-best are \underline{underlined}.}
\vspace{-2mm}
\label{tab:main_results}
\small
\renewcommand\arraystretch{0.95}
\setlength{\tabcolsep}{4pt}
\begin{tabularx}{\textwidth}{
@{}l|
*{4}{>{\centering\arraybackslash}X}|
*{4}{>{\centering\arraybackslash}X}@{}
}
\toprule
\multirow{2}{*}[-0.5\dimexpr\aboverulesep+\belowrulesep+\cmidrulewidth\relax]{\textbf{Method}}
& \multicolumn{4}{c|}{\textbf{Conventional Metrics}}
& \multicolumn{4}{c}{\textbf{MLLM-as-a-Judge}} \\
\cmidrule(lr){2-5} \cmidrule(lr){6-9}
& \textbf{Edit}
& \textbf{A-Qual}
& \textbf{Keep}
& \textbf{Sync}
& \textbf{IF} 
& \textbf{Pres} 
& \textbf{Cons}
& \textbf{V-Qual} \\
\midrule
InstructAV2AV\textsubscript{\textcolor[gray]{0.3}{SIGGRAPH Asia'26}}
& 0.434 & 0.400 & 0.417 & 0.621
& 0.344 & 0.631 & 0.761 & 0.650 \\
AVI-Edit\textsubscript{\textcolor[gray]{0.3}{CVPR'26}}
& 0.512 & \textbf{0.810} & \underline{0.590} & 0.922
& 0.357 & 0.709 & 0.816 & 0.730 \\
UniAVC\textsubscript{\textcolor[gray]{0.3}{arXiv'26}}
& 0.608 & 0.645 & 0.477 & \underline{0.937}
& 0.485 & \underline{0.754} & 0.778 & 0.686 \\
MiniMax H3
& \underline{0.670} & 0.717 & 0.248 & 0.907
& \underline{0.548} & 0.629 & \underline{0.864} & \underline{0.899} \\
\rowcolor{MidnightBlue!5}  \textbf{AVANT}
& \textbf{0.775} & \underline{0.795} & \textbf{0.840} & \textbf{0.938}
& \textbf{0.769} & \textbf{0.808} & \textbf{0.879} & \textbf{0.930} \\
\bottomrule
\end{tabularx}
\end{table*}

%% file: tables/javedit.tex
\begin{table*}[t]
\centering
\caption{\textbf{Quantitative comparison on the JAVEdit Benchmark~\cite{chen2026javedit}.} All metrics follow the original JAVEdit protocol and are higher-is-better ($\uparrow$).
Without any benchmark-specific tuning, the advantage of AVANT carries over to this external benchmark and its independently defined metrics, demonstrating generalization beyond AVANT-Bench.
Best results are in \textbf{bold} and second-best are \underline{underlined}.
}
\vspace{-2mm}
\label{tab:javedit_results}
\small
\setlength{\tabcolsep}{4pt}
\begin{tabularx}{\textwidth}{
@{}l|
*{4}{>{\centering\arraybackslash\hsize=0.9375\hsize}X}
>{\centering\arraybackslash\hsize=1.05\hsize}X
>{\centering\arraybackslash\hsize=1.2\hsize}X@{}
}
\toprule
\textbf{Method}
& \textbf{V-Qual$^{\dagger}$} 
& \textbf{A-Qual$^{\dagger}$} 
& \textbf{AV-Sync} 
& \textbf{IC} 
& \textbf{V-Fidelity} 
& \textbf{AV-Quality}\\
\midrule
InstructAV2AV\textsubscript{\textcolor[gray]{0.3}{SIGGRAPH Asia'26}}
& 0.056 & 1.585 & 0.161 & 3.269 & 4.043 & 3.495 \\
AVI-Edit\textsubscript{\textcolor[gray]{0.3}{CVPR'26}}
& \textbf{0.060} & 2.314 & 0.262 & 3.720 & 3.994 & 3.798 \\
UniAVC\textsubscript{\textcolor[gray]{0.3}{arXiv'26}}
& 0.055 & 2.233 & 0.244 & \underline{4.247} & 4.258 & 3.628 \\
MiniMax H3
& 0.057 & \underline{2.351} & \underline{0.343} & 4.141 & \underline{4.298} & \underline{3.925} \\
\rowcolor{MidnightBlue!5} \textbf{AVANT}
& \underline{0.059} & \textbf{2.399} & \textbf{0.383} & \textbf{4.385} & \textbf{4.374} & \textbf{4.011} \\
\bottomrule
\end{tabularx}
\parbox{\textwidth}{\footnotesize $^{\dagger}$Metrics share names with those in Table~\ref{tab:main_results} but use JAVEdit's definitions.}
\end{table*}

%% file: figures/steps.tex
\begin{figure*}[t]
    \centering
    \captionsetup[sub]{font=footnotesize}
    \includegraphics[width=\textwidth]{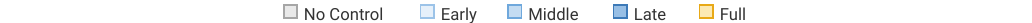}\\[1pt]
    \makebox[\textwidth][c]{%
    \begin{subfigure}[b]{0.35\textwidth}
        \centering
        \includegraphics[width=\linewidth]{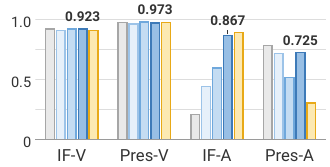}
        \caption{\textbf{Reference masking.}}
        \label{fig:reference_steps}
    \end{subfigure}
    \hspace{0.015\textwidth}
    \begin{subfigure}[b]{0.35\textwidth}
        \centering
        \includegraphics[width=\linewidth]{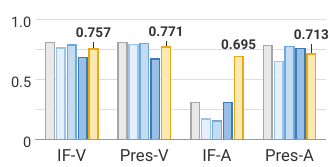}
        \caption{\textbf{Selective reweighting} $V_t\times 4$, $A_r\times 0.25$.}
        \label{fig:reweight_steps}
    \end{subfigure}
    \hspace{0.015\textwidth}
    \begin{subfigure}[b]{0.35\textwidth}
        \centering
        \includegraphics[width=\linewidth]{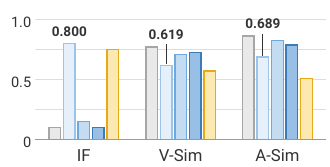}
        \caption{\textbf{Region decoupling.} }
        \label{fig:motion_denosing}
    \end{subfigure}}
    \caption{\textbf{Ablation of control timing.} The effective control stage
varies by mechanism. Reference masking benefits from late-step, selective
reweighting from full-step, and region decoupling from early-step control. AVANT thus selects task-specific denoising windows.}
    \vspace{-3mm}
    \label{fig:bars}
\end{figure*}

%% file: tables/video_only.tex
\begin{table}[t]
\centering
\caption{\textbf{Comparison with video-only editing baselines.}
All videos are evaluated with their audio tracks removed for video-related metrics.
AVANT outperforms dedicated video editors, showing that joint audio-video editing does not compromise visual quality.
Best results are in \textbf{bold} and second-best are \underline{underlined}.}
\vspace{-2mm}
\label{tab:video_only_results}
\small  
\setlength{\tabcolsep}{2.5pt}
\begin{tabularx}{\columnwidth}{
@{}l|
*{4}{>{\centering\arraybackslash\hsize=0.92\hsize}X}
>{\centering\arraybackslash\hsize=1.32\hsize}X@{}
}
\toprule
\textbf{Method}
& \textbf{Edit}
& \textbf{Keep}
& \textbf{IF}
& \textbf{Pres} 
& \textbf{V-Qual}  \\
\midrule
Aurora\textsubscript{\textcolor[gray]{0.3}{Neurips'26}}
& 0.693 & \underline{0.777} & 0.571 & \underline{0.900} & 0.765 \\
Ditto\textsubscript{\textcolor[gray]{0.3}{CVPR'26}}
& 0.690 & 0.195 & 0.458 & 0.455 & 0.680 \\
MiniMax H3
& \underline{0.744} & 0.405 &  \underline{0.666} & 0.709 & \underline{0.899}\\
\rowcolor{MidnightBlue!5} \textbf{AVANT}
& \textbf{0.784} & \textbf{0.786} & \textbf{0.889} & \textbf{0.936} & \textbf{0.930} \\
\bottomrule
\end{tabularx}
\vspace{-4mm}
\end{table}

%% file: sections/4_experiments.tex
\section{Experiments}

\subsection{Benchmark Setup}
\label{sec:benchmark}
\myparagraph{Data Collection.}
As summarized in Table~\ref{tab:task_taxonomy}, AVANT-Bench comprises 265 audio-video clips ranging from 4 to 10 seconds, covering 16 editing tasks in three categories. Joint audio-video editing, our primary focus, accounts for 60\% of the dataset. We collect candidate videos from the evaluation splits of JAVEditBench-150~\cite{chen2026javedit}, AVE-Compass~\cite{wen2026avecompass}, and InsAVE-80K~\cite{zheng2026instructav2av}, manually selecting 245 clips suitable for our task taxonomy. For underrepresented tasks, we generate an additional 20 clips using MiniMax H3~\cite{minimaxh3}. Existing instructions are retained when consistent with our taxonomy and rewritten otherwise, and all samples are manually verified. Detailed source statistics and task definitions are provided in Appendix~\ref{sup:data}.

\myparagraph{Evaluation Protocol.}
We combine four conventional metrics that measure fine-grained signal fidelity with four MLLM-based evaluations that assess instruction-level semantics, as each covers what the other misses.

\textit{Conventional Metrics.}
(i) Editing Accuracy (Edit) uses CLIP-dir~\citep{gal2022stylegan} for visual edits, CLAP-dir~\citep{NEURIPS2025_782906be} for audio edits, and word error rate (WER) against target transcripts for speech edits.
(ii) Content Preservation (Keep) measures the retention of non-target content, using DINOv2~\citep{oquab2024dinov2learningrobustvisual} and LPIPS~\citep{zhang2018unreasonableeffectivenessdeepfeatures} for video, and CLAP, transcript, and speaker similarity for audio.
(iii) Audio Quality (A-Qual) is the Perceptual Quality score of Audiobox-Aesthetics~\citep{tjandra2025metaaudioboxaestheticsunified}.
(iv) Synchronization (Sync) is the SyncNet~\citep{chung2016out} score on speech-containing clips.
Metrics in a dimension are normalized and combined by a geometric mean.

\textit{MLLM-based Evaluation.}
Gemini 3.8 Flash~\citep{google2026gemini38flash} compares each edited clip with its source and instruction through a structured checklist.
(i) Instruction Following (IF) verifies that the edit is applied to the specified instances, quantities, and actions.
(ii) Content Preservation (Pres) assesses whether non-target content remains intact without introducing unintended content.
(iii) Visual Quality (V-Qual) identifies visual artifacts and distortions.
(iv) Audio-Visual Consistency (Cons) rates semantic and temporal audio-visual agreement on a 0--3 scale.
IF, Pres, and V-Qual are reported as pass rates, all normalized to $[0,1]$.

Scores are macro-averaged over tasks, with inapplicable metrics marked as N/A. Unless otherwise noted, results are averaged over three seeds. See Appendix~\ref{sup:metrics} for details. Ablations report modality-specific IF, Pres, and Keep scores for video (V) and audio (A).

\input{tables/first_frame}
\input{figures/motion_reweight}
\subsection{Main Results}
\label{sec:main_results}
\myparagraph{Quantitative Comparison.} 
We compare AVANT against state-of-the-art joint audio-video editing approaches, including InstructAV2AV~\citep{zheng2026instructav2av}, AVI-Edit~\citep{Zheng_2026_CVPR}, UniAVC~\citep{pham2026uniavc}, and MiniMax H3~\citep{minimaxh3}, as well as video-only editors, including Aurora~\citep{yu2026auroraunifiedvideoediting} and Ditto~\citep{Bai_2026_CVPR}. As shown in Table~\ref{tab:main_results}, AVANT leads on seven of eight metrics and ranks second on A-Qual. Its largest gains are in Keep and IF, surpassing the strongest baselines by $0.250$ and $0.221$, respectively. Despite its strong generative capabilities, MiniMax H3 often fails to follow editing instructions and introduces unintended changes, resulting in an IF of $0.548$ and the lowest Keep among all methods ($0.248$). Building on it, AVANT addresses these limitations while retaining these generative strengths, improving IF to $0.769$ and Keep to $0.840$. Per-task results are provided in Appendix~\ref{sup:per_task}.

To examine whether these advantages generalize beyond AVANT-Bench, we further evaluate AVANT on JAVEdit~\citep{chen2026javedit}. Table~\ref{tab:javedit_results} shows that AVANT outperforms competing methods on five of six metrics without benchmark-specific adjustments. These results demonstrate consistent improvements across benchmarks with different evaluation protocols, supporting the generalizability of our approach.

Finally, we investigate whether AVANT's multimodal versatility compromises its visual editing performance by comparing it against specialized video editing methods on AVANT-Bench, evaluating outputs with audio removed. As shown in Table~\ref{tab:video_only_results}, AVANT outperforms all baselines across all metrics, demonstrating that its multimodal capability is compatible with strong visual editing quality.

\myparagraph{Qualitative Comparison.} 
Fig.~\ref{fig:baseline} illustrates two common failure modes of existing methods. InstructAV2AV, AVI-Edit, and UniAVC remain constrained by the source video, retaining the potato's shape in the first example and the cube-rotating motion in the second. MiniMax H3 achieves the object replacement in the first example but, in the second, regenerates entirely new shots instead of preserving the original scene. In contrast, AVANT performs both edits while maintaining the original viewpoint and scene layout, benefiting from a planner that selects a suitable editing route for each instruction. Similar limitations arise in audio, where baselines either retain the source audio or generate sounds inconsistent with the edited video. As the highlighted regions show, AVANT instead modifies the target sounds while maintaining audio-visual consistency. Per-task visualizations are in Appendix~\ref{sup:per_task_vis}.

\input{figures/user_study_figure}
\subsection{Ablation Studies}
\label{sec:ablation}

\myparagraph{Component Analysis.}
AVANT guides the backbone through an edited first frame and attention control over the source. As shown in Table~\ref{tab:first_frame_ablation}, each component alone improves IF over the variant with neither, and combining them achieves the highest IF of $0.750$. Attention control contributes most to instruction following, while first-frame editing mainly strengthens visual preservation, raising Keep-V to $0.943$ by anchoring the scene and preventing the backbone from regenerating non-target content. With both components, the full method completes the edits while keeping Keep-V and Keep-A high, showing that unedited regions are well preserved. The variant with neither attains the highest Keep-A but the lowest IF, suggesting that it often leaves the source audio unchanged instead of performing the edit.

\myparagraph{Control Timing.}
Different editing tasks may favor attention control at different denoising stages~\cite{li2025superedit}, so we study the timing of each control mechanism. For reference masking, late-stage control best balances audio instruction following and preservation, as shown in Fig.~\ref{fig:reference_steps}. Selective reweighting instead requires full-stage control, which achieves the highest audio instruction following at a moderate cost in audio preservation in Fig.~\ref{fig:reweight_steps}. In contrast, region decoupling is most effective with early-stage control, whereas middle- and late-stage control produce progressively smaller changes to the source, as illustrated in Figs.~\ref{fig:motion_denosing} and~\ref{fig:motion}. These findings motivate AVANT's task-dependent selection of control stages.

\myparagraph{Attention Reweighting.}
The effectiveness of selective reweighting depends critically on its reweighting factors, which we vary for reference-audio and target-video. As shown in Fig.~\ref{fig:reweight_factor}, insufficient suppression of reference-audio attention leads the model to copy the source audio, whereas excessive suppression, with masking as the extreme case, triggers audio regeneration and loses non-target content. Conversely, strengthening target-video attention improves instruction following, but excessive amplification degrades visual preservation, possibly because the edit propagates beyond the target region. We therefore set the factors to $0.25$ and $4$ for the best trade-off between editing accuracy and content preservation. The audio reweighting in region decoupling is analyzed in Appendix~\ref{sup:reweight}.

\subsection{User Study}
As the ultimate goal of video editing is to produce results that appear faithful and convincing to human viewers, we conduct a user study on 66 videos sampled with stratification across all 16 tasks of AVANT-Bench. We compare AVANT against MiniMax H3, its generative backbone, and AVI-Edit, a strong joint audio-video editing baseline. In a blind evaluation, 30 volunteers assess edited results presented in randomized order alongside the source video and editing instruction, with each result rated independently by three volunteers. They answer a checklist aligned with our MLLM judge, which yields three perceived pass rates. (i) Success measures whether the requested audio and video edits are correctly performed. (ii) Fidelity assesses whether non-target content is preserved without introducing unintended content. (iii) Cleanness evaluates the absence of visible artifacts. The sampling breakdown and the complete checklist are provided in Appendix~\ref{sup:user_sampling} and~\ref{sup:check_list}.

As shown in Fig.~\ref{fig:user_study}, AVANT leads on all three scores, in line with the automatic evaluation in Table~\ref{tab:main_results}. MiniMax H3 is comparable to AVANT in Cleanness but lags substantially in both Success and Fidelity. As the two share the same backbone, this gap highlights the benefits of our planning and control pipeline. AVI-Edit scores lowest in Success, as its instance-level design based on mask refinement and audio guidance generalizes poorly beyond local edits.

%% file: tables/first_frame.tex
\begin{table}[t]
\centering
\caption{\textbf{Ablation of first-frame editing and attention control} on tasks involving reference masking and selective reweighting. Both improve editing, and combining them performs best.}
\vspace{-2mm}
\label{tab:first_frame_ablation}
\small
\setlength{\tabcolsep}{0pt}
\renewcommand\arraystretch{0.9}
\begin{tabular*}{\linewidth}{@{\extracolsep{\fill}}ccccc@{}}
\toprule
\textbf{First Frame}
& \textbf{Attention}
& \textbf{IF}
& \textbf{Keep-V}
& \textbf{Keep-A}\\
\midrule
\ding{55} & \ding{55} & 0.386 & 0.714 & 0.898 \\
\ding{51} & \ding{55} & 0.595 & 0.943 & 0.794 \\
\ding{55} & \ding{51} & 0.719 & 0.827 & 0.812 \\
\ding{51} &\ding{51} & 0.750 & 0.856 & 0.789 \\
\bottomrule
\end{tabular*}
\vspace{-4mm}
\end{table}

%% file: figures/motion_reweight.tex
\begin{figure}[t]
\centering
    \includegraphics[width=\linewidth]{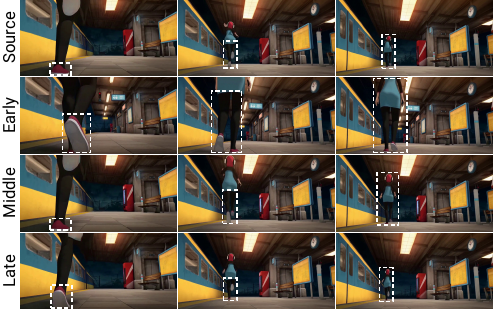}
    \caption{\textbf{Visualization of motion editing at different denoising steps.} Given an instruction to change a person from running to walking, only early-stage attention control successfully modifies the action. Other settings largely preserve the original running motion, with occasional changes in pace.}
    \label{fig:motion}
\nextfloat  

\vspace{6pt}
\input{figures/reweight_factos}
\end{figure}

%% file: figures/reweight_factos.tex
\begin{minipage}{\columnwidth}
\centering
    \begin{subfigure}[h]{0.48\linewidth}
        \centering
        \includegraphics[width=\linewidth]{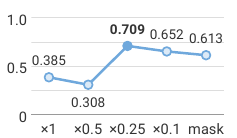}
        \caption{IF-A}
        \label{fig:audio_if}
    \end{subfigure}
    \begin{subfigure}[h]{0.48\linewidth}
        \centering
        \includegraphics[width=\linewidth]{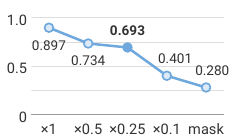}
        \caption{Pres-A}
        \label{fig:audio-pres}
    \end{subfigure}
    \begin{subfigure}[h]{0.48\linewidth}
        \centering
        \includegraphics[width=\linewidth]{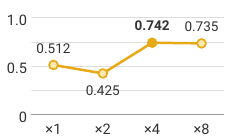}
        \caption{IF-V}
        \label{fig:video-if}
    \end{subfigure}
    \begin{subfigure}[h]{0.48\linewidth}
        \centering
        \includegraphics[width=\linewidth]{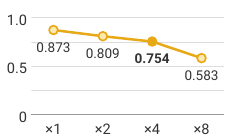}
        \caption{Pres-V}
        \label{fig:video-pres}
    \end{subfigure}
    \vspace{-1mm}
    \caption{\textbf{Effect of attention reweighting on joint audio-video editing.} Reference audio and target video weights are varied in a–b and c–d, respectively, with the other fixed at $\alpha = 4$ and $\beta = 0.25$. Moderate reweighting improves IF at a modest cost in preservation, whereas excessive reweighting compromises it. }
    \vspace{-4mm}
    \label{fig:reweight_factor}
\end{minipage}

%% file: figures/user_study_figure.tex
\begin{figure}[t]
\centering
    \includegraphics[width=\linewidth]{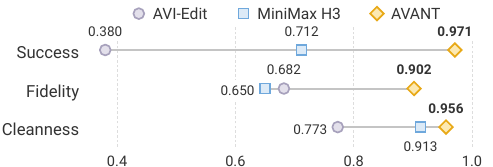}
    \caption{\textbf{Human Evaluation Results.} Human ratings of AVANT and two baselines on a task-stratified subset of AVANT-Bench, averaged over three annotators per result. Higher is better.}
    \vspace{-4mm}
    \label{fig:user_study}
\end{figure}

%% file: sections/5_conclusion.tex
\section{Conclusion}
In this work, we presented \textbf{AVANT}, an agentic, training-free framework for joint audio-video editing. AVANT controls the attention of a pretrained audiovisual generative model at inference time, enabling precise and coherent joint editing without paired editing data. An agentic pipeline translates complex editing requests into structured, executable editing plans. On AVANT-Bench and existing benchmarks, covering both joint and video-only editing, AVANT consistently outperforms prior methods. Together, agentic planning and attention control extend editing from the video-only to the joint audio-video setting. We believe this points to the broader potential of agentic frameworks for flexible and controllable multimodal content creation.

%% file: sections/6_suppl.tex
\clearpage
\appendix
\raggedbottom

\section*{Table of Contents}
\input{sections_supp/0_content}

\setlength{\textfloatsep}{10pt plus 1pt minus 2pt}
\setlength{\floatsep}{10pt plus 8pt minus 2pt}
\renewcommand{\topfraction}{0.95}
\renewcommand{\textfraction}{0.04}
\vspace{-6pt}  
\input{sections_supp/1_implement}
\input{sections_supp/2_avant_bench}
\setlength{\textfloatsep}{20pt plus 2pt minus 4pt}  
\setlength{\floatsep}{12pt plus 2pt minus 2pt}
\renewcommand{\topfraction}{0.9}
\renewcommand{\textfraction}{0.08}
\input{sections_supp/3_qualitative}

\input{sections_supp/4_quantitative}
\input{sections_supp/5_ablation}

\input{sections_supp/6_user_study}
\input{sections_supp/7_limitations}

%% file: sections_supp/0_content.tex
\appendix

\makeatletter
\newcommand{\appentry}[3]{
  {\hyphenpenalty=\@M \exhyphenpenalty=\@M
   \rightskip=2em plus 1fil \parfillskip=-\rightskip
   \setbox\z@=\hbox{#1~~~~}%
   \leavevmode\copy\z@ #2\nobreak\dotfill\nobreak\hbox to 2em{\hss #3}%
   \parshape 2 \@totalleftmargin \linewidth
     \dimexpr\@totalleftmargin+\wd\z@\relax \dimexpr\linewidth-\wd\z@\relax
   \par}%
}
\makeatother
\newcommand{\appitem}[1]{\appentry{\textbf{\ref{#1}}}{\textbf{\nameref{#1}}}{\pageref{#1}}}
\newcommand{\appsubitem}[1]{\appentry{\ref{#1}}{\nameref{#1}}{\pageref{#1}}}
\begin{itemize}[label={}, leftmargin=0pt, itemsep=5pt, parsep=0pt, topsep=0pt]
  \item \appitem{sup:implement}
    \begin{itemize}[label={}, itemsep=3pt, parsep=0pt, topsep=3pt]
      \item \appsubitem{sup:minimax}
      \item \appsubitem{sup:perception}
      \item \appsubitem{sup:prompt}
      \item \appsubitem{sup:routing}
      \item \appsubitem{sup:audio}
      \item \appsubitem{sup:hyperparams}
      \item \appsubitem{sup:baselines}
    \end{itemize}

  \item \appitem{sup:avant_bench}
    \begin{itemize}[label={}, itemsep=3pt, parsep=0pt, topsep=3pt]
      \item \appsubitem{sup:data}
      \item \appsubitem{sup:metrics}
    \end{itemize}

  \item \appitem{sup:qualitative}
    \begin{itemize}[label={}, itemsep=3pt, parsep=0pt, topsep=3pt]
      \item \appsubitem{sup:minimax_limitation}
      \item \appsubitem{sup:per_task_vis}
    \end{itemize}

  \item \appitem{sup:quantitative}
    \begin{itemize}[label={}, itemsep=3pt, parsep=0pt, topsep=3pt]
      \item \appsubitem{sup:per_task}
      \item \appsubitem{sup:javedit}
      \item \appsubitem{sup:runtime}
      \item \appsubitem{sup:planner_acc}
    \end{itemize}

  \item \appitem{sup:ablation}
    \begin{itemize}[label={}, itemsep=3pt, parsep=0pt, topsep=3pt]
      \item \appsubitem{sup:reweight}
    \end{itemize}

  \item \appitem{sup:user_study}
    \begin{itemize}[label={}, itemsep=3pt, parsep=0pt, topsep=3pt]
      \item \appsubitem{sup:user_sampling}
      \item \appsubitem{sup:user_protocol}
      \item \appsubitem{sup:check_list}
    \end{itemize}

  \item \appitem{sup:limitation}
    \begin{itemize}[label={}, itemsep=3pt, parsep=0pt, topsep=3pt]
      \item \appsubitem{sup:failure}
      \item \appsubitem{sup:future}
    \end{itemize}
\end{itemize}

%% file: sections_supp/1_implement.tex
\section{Additional Implementation Details}
\label{sup:implement}
\vspace{-7pt}  
\subsection{MiniMax H3}
\label{sup:minimax}
\input{figures_supp/minimax}
\input{figures_supp/perception}
\input{figures_supp/prompts}
MiniMax H3~\citep{minimaxh3} is an open-weight model that jointly generates 24\,fps video and stereo audio from text and optional image, video, or audio references.
We use its CFG-distilled Ref2VA checkpoint without fine-tuning.

\myparagraph{Architecture.}
As shown in Fig.~\ref{fig:minimax}, H3-Encoder (Qwen3-VL-32B) processes the text prompt and source video, while H3-VisualVAE compresses the video and first frame by $16\times$ spatially and $4\times$ temporally, and H3-AudioVAE encodes stereo channels separately at 40\,Hz. The H3-Omni-Transformer uses a single-stream DiT with shared attention and feed-forward layers but modality-specific AdaLN and input/output projections. At each denoising step, modality-specific heads predict video and audio velocities, and the final $(V_t, A_t)$ are decoded into $(\tilde V,\tilde A)$.

\subsection{Perception Content}
\label{sup:perception}
The perception context $C$ contains global, visual, audio, and audio-visual information, as illustrated in Fig.~\ref{fig:perception}.
Qwen3-Omni~\citep{xu2025qwen3omnitechnicalreport} analyzes the source video and audio to populate most fields, while specialized tools provide precise timing and localization.
We use FFmpeg for shot detection, Silero VAD~\citep{silero2021vad} and Whisper large-v3~\citep{radford2023robust} for speech segmentation and transcription, speaker embedding clustering for diarization, and SAM3~\citep{carion2026sam} for subject tracking.

\subsection{Prompts}
\label{sup:prompt}
We provide the prompts for the two planner stages and multimodal perception in Figs.~\ref{fig:prompt_stage1}--\ref{fig:prompt_stage2}, along with the MiniMax H3 prompt structure $p_H$ in Fig.~\ref{fig:prompt_h3}.

\subsection{Routing}
\label{sup:routing}
Table~\ref{tab:routing} summarizes task-specific tool routing based on the editing plan $E$ produced by the planner (Sec.~\ref{method:agentic_pipeline}).
Some tasks use simpler or alternative routes when they yield better results in practice. Speech Content, Speaker Appearance \& Speech, and Sound Source Addition require no attention control, as $p_H$ and $\hat F_0$ already guide the edits. Removal tasks additionally use Region Decoupling on the target, while Sound Source Removal and Scene \& Ambience use SAM Audio and Stable Audio 3, respectively, to edit the source audio and preserve other sounds.
\input{tables/routing}

\subsection{Audio-Only Editing}
\label{sup:audio}
\myparagraph{Sound Addition.}
Since sound addition requires no visual changes, we edit $A$ directly rather than regenerate it with $G_{\mathrm{H3}}$.
The perception model determines the type, loudness, and time span of each sound specified in $p_A$.
Stable Audio 3 generates the sounds, which are mixed into $A$ at their specified spans and combined with the unchanged $V$.

\myparagraph{Sound Removal.}
Removal follows the same planning process, with the planner specifying the target in the editing plan $E$.
SAM Audio separates each sound in $p_A$ from $A$, and the residual replaces the source audio only within the corresponding spans, preserving the rest of the soundtrack.

\myparagraph{Voice Conversion.}
External voice conversion requires chaining voice separation, timbre conversion, and remixing, which can be unstable and accumulate errors across stages.
We therefore perform voice conversion directly within $G_{\mathrm{H3}}$ using Reference Masking to suppress source timbre, keeping only the generated audio so that $V$ remains unchanged.

\subsection{Final Configuration and Hyperparameters}
\label{sup:hyperparams}
\myparagraph{Implementation Details.}
Table~\ref{tab:components} lists the models used in AVANT and the settings of $G_{\mathrm{H3}}$.
Attention control is applied to target queries in all 50 DiT blocks, with the settings of each strategy in Table~\ref{tab:hyperparams}.

\subsection{Baseline Settings}
\label{sup:baselines}
In Sec.~\ref{sec:main_results}, we compare AVANT against two groups of baselines. The joint audio-video editors include InstructAV2AV, AVI-Edit, UniAVC, and MiniMax H3. The video-only editors, Aurora and Ditto, are evaluated without audio and included only in Table~\ref{tab:video_only_results}. All baselines use official implementations, released checkpoints, and default inference settings unless otherwise specified. Each receives the same source clip and unmodified editing instruction as AVANT.

\myparagraph{InstructAV2AV.}
InstructAV2AV~\citep{zheng2026instructav2av} fine-tunes the 5-second Ovi joint generator~\citep{low2025ovi} on InsAVE-80K for audio-video editing, providing six task-specific checkpoints.
We select insertion for the three addition tasks, removal for the three removal tasks, identity cloning for Voice Conversion, identity-plus-voice cloning for Speech Content, voice cloning for Speaker Appearance \& Speech unless a new voice is requested, and general for all remaining tasks.
\input{tables/components}
\input{tables/hyperparams}

\myparagraph{AVI-Edit.}
AVI-Edit~\citep{Zheng_2026_CVPR} edits masked instances in sync with an edited soundtrack, using Wan2.2-TI2V-5B~\citep{wan2025wan} and a granularity-aware mask refiner.
Besides the instruction, it requires an instance mask, an edited-scene caption, and an edited soundtrack.
We automate the user-provided mask and caption in the demo using Qwen3-Omni~\citep{xu2025qwen3omnitechnicalreport} to generate the caption and identify the target from the instruction and source video, followed by SAM3~\citep{carion2026sam} for segmentation.
We use box masks for additions, full-frame masks for scene edits, and empty masks for off-screen sounds, manually correcting obvious errors.

\myparagraph{UniAVC.}
UniAVC~\citep{pham2026uniavc} is a unified audio-video model built on LTX-2~\citep{hacohen2026ltx}.
A single model handles joint generation, cross-modal synthesis, and instruction-guided editing of either or both modalities.
We use its official text-audio-video-to-audio-video editing entry point.

\myparagraph{MiniMax H3.}
We use MiniMax H3 in Ref2VA mode, providing the source video and audio as references and the original editing instruction in its structured prompt format. For a fair comparison, the baseline uses the same checkpoint and 50 denoising steps as AVANT.

\myparagraph{Aurora.}
Aurora~\citep{yu2026auroraunifiedvideoediting} is an agentic video editor that uses Qwen3-VL to reformulate instructions, classify edit types, and optionally localize targets with GroundingDINO and SAM.
Editing is performed by Wan2.2-TI2V-5B conditioned on a frozen Qwen3.5 encoder.
We follow the official agentic protocol with the released checkpoint, enabling instruction rewriting and mask grounding while disabling web image search.
As the editor operates on 81 frames, we resample each input accordingly and restore the original frame count and frame rate after editing, following the protocol for variable-length videos.

\myparagraph{Ditto.}
Ditto~\citep{Bai_2026_CVPR} introduces Editto, an instruction-guided video editor trained on Ditto-1M, a large-scale synthetic dataset of video editing pairs.
Editto uses a lightweight adapter built on Wan2.1-VACE-14B~\citep{Jiang_2025_ICCV}.
We use the released general-purpose checkpoint with the official inference script and default settings, resampling inputs to 73 frames and outputs back to their original frame counts.

%% file: figures_supp/minimax.tex
\begin{figure}[t]
\centering
\includegraphics[width=\linewidth]{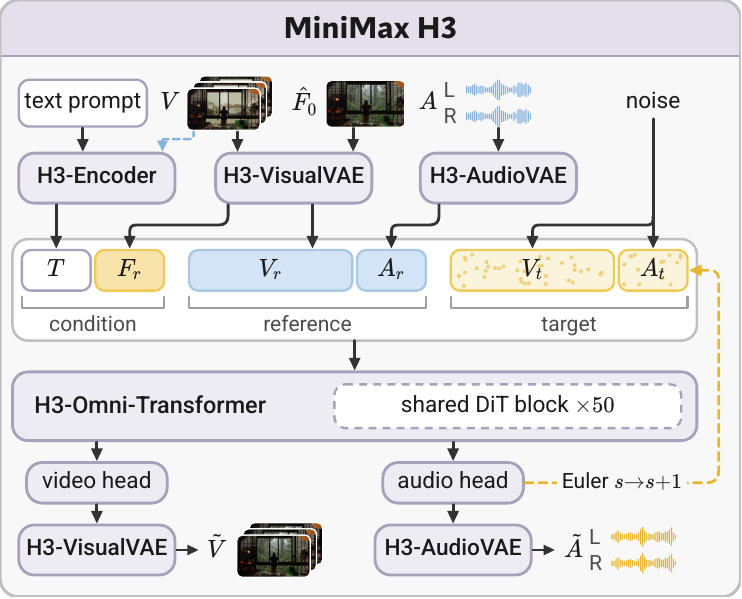}
\caption{\textbf{Architecture of MiniMax H3 in the Ref2VA mode.}}
\label{fig:minimax}
\vspace{-2mm}
\end{figure}

%% file: figures_supp/perception.tex
\definecolor{percback}{HTML}{EEECF3}
\definecolor{percframe}{HTML}{A7A1BC}
\definecolor{percnote}{HTML}{8C8C8C}
\newcommand{\percgroup}[2]{\multicolumn{2}{@{}l}{#1:\ \textcolor{percnote}{\# #2}}}
\begin{figure}[t]
\centering
\begin{tcolorbox}[colback=percback, colframe=percframe, boxrule=0.8pt, toprule=5pt, arc=2mm,
                  left=5pt, right=5pt, top=5pt, bottom=5pt]
\fontfamily{lmtt}\footnotesize
\setlength{\tabcolsep}{0pt}
\begin{tabularx}{\linewidth}{@{\hspace{1em}}l@{\hspace{0.6em}}>{\raggedright\arraybackslash}X@{}}
\percgroup{global}{per clip} \\
summary:        & setting, main subjects, events \\
camera:         & framing and camera motion \\
shot\_cuts:     & times of hard cuts \\
notes:          & music, occlusions, on-screen text \\[3pt]
\percgroup{visual}{per entity} \\
name:           & short distinguishing description \\
segment\_prompt: & 1-3 word noun phrase for SAM3 \\
location:       & position and visible spans \\
attributes:     & clothing, color, material \\
subject\_track: & subject box over time \\[3pt]
\percgroup{audio}{per sound event} \\
label:          & sound phrase for SAM Audio \\
category:       & speech|effect|music|ambience \\
spans:          & audible spans and loudness \\
transcript:     & words of each speech turn \\
speaker:        & speaker of each speech turn \\[3pt]
\percgroup{audio\_visual}{per entity-sound pair} \\
source:         & producing entity or off-screen \\
coupling:       & weak | semantic | synchronized | causal \\
\end{tabularx}
\end{tcolorbox}
\vspace{-3mm}
\caption{\textbf{Structure of the perception context $C$.} Subject track, transcript, and speaker are produced only when requested.}
\label{fig:perception}
\vspace{-2mm}
\end{figure}

%% file: figures_supp/prompts.tex
\definecolor{promptback}{HTML}{F8F8F8}
\definecolor{promptframe}{HTML}{BFBFBF}
\definecolor{promptnote}{HTML}{8C8C8C}
\definecolor{promptmodback}{HTML}{EEECF3}
\definecolor{promptmodframe}{HTML}{A7A1BC}
\providecommand{\pnote}[1]{\textcolor{promptnote}{#1}}
\providecommand{\pli}{\par\hangindent=1.6em\hangafter=1\makebox[1.6em][l]{\hspace{0.5em}-}}
\providecommand{\plii}{\par\hangindent=5.3em\hangafter=1\makebox[5.3em][l]{\hspace{4.2em}-}}
\providecommand{\pkv}[3]{\par\hangindent=#1\hangafter=1\makebox[#1][l]{#2}#3}
\providecommand{\pgap}{\par\vspace{3pt}}
\providecommand{\pbl}{\char123\relax}
\providecommand{\pbr}{\char125\relax}
\tcbset{promptbox/.style={colback=promptback, colframe=promptframe, boxrule=0.8pt, toprule=5pt, arc=2mm,
                          left=5pt, right=5pt, top=5pt, bottom=5pt},
       promptboxmod/.style={promptbox, colback=promptmodback, colframe=promptmodframe}}

\begin{figure}[t]
\centering
\begin{tcolorbox}[promptbox]
\fontfamily{lmtt}\footnotesize\raggedright\setlength{\parindent}{0pt}
\pnote{\# stage 1:}\par
You are the planner of an audio-video editing agent. Nothing has been perceived yet.\pgap
\pnote{instruction: \pbl{}$I$\pbr{}\quad duration: \pbl{}seconds\pbr{}\quad first frame: \pbl{}$F_0$\pbr{}}\pgap
1. task: pick exactly one from \pnote{\pbl{}the definitions of all 16 tasks\pbr{}}.
\pli A look, a style, a setting, or an added, removed or replaced object is edited from the first frame.
     Motion changes what a subject does over time, and its sound comes with it. When unsure, choose the
     first-frame task.
\pli A sound is Off-screen when its source is never visible, otherwise it is a Sound Source.\pgap
2. subject: the SAM3 phrase (1-3 words, such as "girl", "dog") of what the edit is about, or null.\pgap
3. perception: the items to perceive.
\pli scene: the scene report, for every task except Off-screen Sound Addition.
\pli speech: the timed transcript with speakers, whenever the edit touches speech.
\pli subject\_track: the subject's box over time, for Motion.\pgap
Do not invent facts about the clip. Reply with one JSON object:\par
\pbl{}"task": ..., "subject": ..., "perception": [...], "rationale": ...\pbr{}
\end{tcolorbox}
\vspace{-3mm}
\caption{\textbf{Planner prompt, stage 1.}  The planner classifies the task $k$ and specifies perception request $p_C$ with items and subject. Gray text denotes comments and runtime inputs.}
\label{fig:prompt_stage1}
\vspace{-2mm}
\end{figure}

\begin{figure}[t]
\centering
\begin{tcolorbox}[promptbox]
\fontfamily{lmtt}\footnotesize\raggedright\setlength{\parindent}{0pt}
\pnote{\# perception: scene item}\par
You are the perception agent of an audio-video editing system. Watch the clip and listen to its
soundtrack, then write a scene report for agents that cannot see or hear it. Report only what is
really there.\pgap
Reply with one JSON object with the fields of Fig.~\ref{fig:perception}.
\pli One entity per instance; location tells instances of the same category apart. A segment\_prompt is a category noun that SAM3 can match ("man", "red car"), not a description.
\pli Speech turns come first in spoken order, then effects, music and ambience. A silent track is one
     "room tone" entry.
\pli coupling: weak (could be anything), semantic (plausible source), synchronized (lips or impacts
     match in time) or causal (caused by a visible action).
\pli Times are in seconds and never exceed the clip duration.
\end{tcolorbox}
\vspace{-3mm}
\caption{\textbf{Perception prompt.} Qwen3-Omni writes the scene part of the context $C$. The speech and subject-track items of $p_C$ are measured by tools instead.}
\label{fig:prompt_perception}
\vspace{-2mm}
\end{figure}

\begin{figure}[t]
\centering
\begin{tcolorbox}[promptbox]
\fontfamily{lmtt}\footnotesize\raggedright\setlength{\parindent}{0pt}
\pnote{\# stage 2:}\par
You are the planner of an audio-video editing agent. Write the editing plan, filling only the fields
the task uses and setting the others to null. Use only facts from the scene report.\pgap
\pnote{instruction: \pbl{}$I$\pbr{}\quad first frame: \pbl{}$F_0$\pbr{}\quad task: \pbl{}$k$\pbr{}\quad context: \pbl{}$C$\pbr{}}\pgap
\pkv{4.2em}{p\_H}{prompt for MiniMax H3, in the format of Fig.~\ref{fig:prompt_h3}.}
\pkv{4.2em}{p\_F}{instruction for GPT-Image-2.5 to edit the first frame.}
\plii Write each new object as one noun phrase "<colour> <finish> <material> <object> with <details>".
      Never leave a choice open, since p\_F and p\_H must show the same thing.
\plii Name what stays exactly the same: people, pose, objects, background, lighting, composition.
\pkv{4.2em}{p\_M}{SAM3 phrase of the region to control.}
\pkv{4.2em}{p\_A}{add: sounds for Stable Audio 3 ("heavy rain on a tin roof"); remove: a SAM Audio
      phrase ("woman speaking").}
\pkv{4.2em}{S\_attn}{reference\_masking | selective\_reweighting | region\_decoupling | null.}\pgap
Reply with one JSON object:\par
\pbl{}"p\_H": ..., "p\_F": ..., "p\_M": ..., "p\_A": \pbl{}"add": [...], "remove": ..., "spans": [...]\pbr{},
"S\_attn": ..., "rationale": ...\pbr{}
\end{tcolorbox}
\vspace{-3mm}
\caption{\textbf{Planner prompt, stage 2.} Conditioned on the task $k$ and the context $C$, the planner writes the editing plan $E=(p_H,p_F,p_M,p_A,S_{\mathrm{attn}})$. Table~\ref{tab:routing} lists the fields each task uses.}
\label{fig:prompt_stage2}
\vspace{-2mm}
\end{figure}

\begin{figure}[t]
\centering
\begin{tcolorbox}[promptboxmod]
\fontfamily{lmtt}\footnotesize\raggedright\setlength{\parindent}{0pt}
\pnote{\# p\_H: six sections, in this order}\par
subject\_definitions:
\pli <Subject N> is the <person or object> in <Video 1>, with <appearance>.
\pli <Video 1> is the source video for editing.
\pli <Audio 1> is the synchronized audio track of <Video 1>, <its role>.\pgap
summary:
\pli [<edit types>] The target video is an edited version of <Video 1>. <The target video and the
     role of each label.>\pgap
retention\_analysis:
\pli <Subject N>: fully\_preserved | partially\_preserved - <what is kept and changed>.
\pli <Video 1>: fully\_preserved | partially\_preserved - <what is kept and changed>.
\pli <Audio 1>: fully\_copy | partially\_copy | reference - <what is kept and replaced>.\pgap
detailed\_description:
\pli <Visual style.> [Shot 1] <Subjects, environment, lighting, actions, camera and sounds in playback
     order, and when the edit takes effect.> [Shot 2] At MM:SS.mmm, <only after a visible cut>.\pgap
overall\_soundscape:
\pli <Ambience and physical sounds.>\pgap
non\_diegetic\_music:
\pli <Audience-only music, or N/A.>\pgap
\pnote{\# rules}\par
\pli Write in English, except spoken lines, which go verbatim as <Subject 1> (S1) says, <d>[Language]
     ...</d>.
\pli Use only <Video 1>, <Audio 1> (if the clip has sound) and <Subject N> for things actually seen.
\pli Describe only what the context reports, and keep everything the instruction does not change
     identical to <Video 1>.
\pli Describe every new or changed thing exactly as p\_F does.
\pli New speech keeps the voice of <Audio 1>, unless the task changes the voice. Then <Audio 1> is
     only a reference, and the new voice is described.
\end{tcolorbox}
\vspace{-3mm}
\caption{\textbf{Structure of the MiniMax H3 prompt $p_H$.} MiniMax H3 takes a structured prompt that describes the target video with labels for the reference inputs. The planner fills the six sections following the rules below them.}
\label{fig:prompt_h3}
\vspace{-2mm}
\end{figure}

%% file: tables/routing.tex
\begin{table}[t]
\centering
\caption{\textbf{Tools used by each editing task.} H3: MiniMax H3 ($p_H$); \mbox{GPT-Img}: GPT-Image-2.5 ($p_F$); SAM3 ($p_M$); SAM-A: SAM Audio and SA3: Stable Audio 3 ($p_A$). Attention control ($S_{\mathrm{attn}}$, Sec.~\ref{method:attention_control}): Reference Masking (RM), Selective Reweighting (SR), Region Decoupling (RD).}
\vspace{-2mm}
\label{tab:routing}
\small  
\setlength{\tabcolsep}{4pt}
\begin{tabularx}{\columnwidth}{@{}l>{\raggedright\arraybackslash}Xc@{}}
\toprule
\textbf{Task} & \textbf{Tools} & $S_{\mathrm{attn}}$ \\
\midrule
\multicolumn{3}{@{}l}{\textit{Video-only}} \\
\quad Appearance \& Style          & H3, GPT-Img              & -- \\
\quad Background Replacement       & H3, GPT-Img              & -- \\
\quad Silent Object Addition       & H3, GPT-Img              & -- \\
\quad Silent Object Removal        & H3, GPT-Img, SAM3        & RD \\
\quad Silent Object Replacement    & H3, GPT-Img              & -- \\
\midrule
\multicolumn{3}{@{}l}{\textit{Audio-only}} \\
\quad Off-screen Sound Addition    & SA3                      & -- \\
\quad Off-screen Sound Removal     & SAM-A                    & -- \\
\quad Voice Conversion             & H3                       & RM \\
\midrule
\multicolumn{3}{@{}l}{\textit{Joint AV}} \\
\quad Speech Content               & H3                       & -- \\
\quad Motion                       & H3, SAM3                 & RD \\
\quad Scene \& Ambience            & H3, GPT-Img, SA3         & -- \\
\quad Speaker Identity Swap        & H3, GPT-Img              & RM \\
\quad Speaker Appearance \& Speech & H3, GPT-Img              & -- \\
\quad Sound Source Addition        & H3, GPT-Img              & -- \\
\quad Sound Source Removal         & H3, GPT-Img, SAM3, SAM-A & RD \\
\quad Sound Source Replacement     & H3, GPT-Img              & SR \\
\bottomrule
\end{tabularx}
\end{table}

%% file: tables/components.tex
\begin{table}[t]
\centering
\caption{\textbf{Models and generator settings used in AVANT.}}
\vspace{-2mm}
\label{tab:components}
\small
\setlength{\tabcolsep}{4pt}
\begin{tabularx}{\columnwidth}{@{}l>{\raggedright\arraybackslash}X@{}}
\toprule
\textbf{Component} & \textbf{Model / Setting} \\
\midrule
\multicolumn{2}{@{}l}{\textit{Agent}} \\
\quad Planner $\mathcal P_{\mathrm{plan}}$      & GPT-6.1-sol~\citep{openai2026gpt61sol} \\
\quad Perception $\mathcal P_{\mathrm{perc}}$   & Qwen3-Omni-30B-A3B-Instruct~\citep{xu2025qwen3omnitechnicalreport} \\
\midrule
\multicolumn{2}{@{}l}{\textit{Editing tools}} \\
\quad First-frame editing & GPT-Image-2.5~\citep{openai2026gptimage25} \\
\quad Segmentation        & SAM3~\citep{carion2026sam} \\
\quad Sound generation    & Stable Audio 3 Medium, Small-SFX~\citep{evans2026stableaudio3} \\
\quad Sound separation    & SAM Audio Large~\citep{shi2025samaudiosegmentaudio} \\
\midrule
\multicolumn{2}{@{}l}{\textit{Generator $G_{\mathrm{H3}}$}} \\
\quad Model               & MiniMax H3~\citep{minimaxh3} \\
\quad Denoising steps     & 50 \\
\quad Output frame rate   & 24\,fps \\
\bottomrule
\end{tabularx}
\end{table}

%% file: tables/hyperparams.tex
\begin{table}[t]
\centering
\caption{\textbf{Attention-control settings.}}
\vspace{-2mm}
\label{tab:hyperparams}
\small
\setlength{\tabcolsep}{4pt}
\begin{tabularx}{\columnwidth}{@{}>{\raggedright\arraybackslash}Xllc@{}}
\toprule
\textbf{Strategy} & $(i,j)$ & $w_{ij}$ & \textbf{Steps} \\
\midrule
Reference Masking     & $A_t\times A_r$                & $0$             & 50--100\% \\
\addlinespace[3pt]
Selective Reweighting & $A_t\times V_t$                & $\alpha=4$      & 0--100\% \\
                      & $A_t\times A_r$                & $\beta=0.25$    & 0--100\% \\
\addlinespace[3pt]
Region Decoupling     & $V_t^R\times(V_r\cup A_r)$     & $0$             & 0--25\% \\
                      & $A_t\times(V_r\cup A_r)$       & $\beta=0.25$    & 0--25\% \\
\bottomrule
\end{tabularx}
\end{table}

%% file: sections_supp/2_avant_bench.tex
\section{AVANT-Bench Details}
\label{sup:avant_bench}

\subsection{Data Construction}   \label{sup:data}
\myparagraph{Task Definitions.}
Most tasks in Table~\ref{tab:task_taxonomy} are self-explanatory, so we clarify only key distinctions. \textbf{Silent Object} edits preserve the source audio, whereas \textbf{Sound Source} edits modify visible sources and their sounds. \textbf{Off-screen Sound} tasks target sources outside the frame. \textbf{Voice Conversion} changes the timbre of an off-screen voice without altering its words. \textbf{Speech Content} changes an on-screen speaker's words, retaining their voice and synchronizing lip movements with the new speech. \textbf{Speaker Identity Swap} changes both appearance and voice. In contrast, \textbf{Speaker Appearance \& Speech} changes appearance and spoken words but retains the original voice. \textbf{Motion} edits modify actions and their sounds, and \textbf{Scene \& Ambience} edits alter the environment and ambient audio.

\myparagraph{Source Data.}
Real clips are drawn exclusively from the evaluation splits of JAVEditBench-150~\cite{chen2026javedit}, AVE-Compass~\cite{wen2026avecompass}, and InsAVE-80K~\cite{zheng2026instructav2av}. To cover underrepresented tasks such as global stylization, off-screen narration, and cross-language dubbing, we generate 20 additional clips using MiniMax H3.

\myparagraph{Clip Selection and Verification.}
We select clips that (i) last 4--10\,s, (ii) have no letterbox or pillarbox borders, (iii) contain no shot cuts for visual editing tasks, (iv) are not reused across samples, and (v) have clearly identifiable edit targets. We further exclude clips with heavily overlapping sound sources. All clips and instructions are manually verified for clip-instruction alignment and task relevance.

\input{figures_supp/minimax_limit}
\subsection{Evaluation Metrics}  \label{sup:metrics}
\myparagraph{Conventional Metrics.}
Qwen3-Omni~\cite{xu2025qwen3omnitechnicalreport} generates source and target captions for video and audio. Video metrics use 16 sampled frame pairs, aligned by letterbox cropping, resizing, and a SIFT-based~\cite{lowe2004distinctive} similarity transform. Raw scores are linearly mapped and clipped to $[0,1]$ using anchors $[r_0,r_1]$ ($r_0\mapsto0$, $r_1\mapsto1$), then aggregated by geometric mean within each dimension.

\textit{Edit.}
CLIP-dir measures the mean cosine similarity between visual and textual edit directions using CLIP ViT-L/14~\cite{radford2021learning}; CLAP-dir applies the same metric to audio using LAION-CLAP~\cite{wu2023large}, both with anchors $[0,0.2]$. Speech editing uses Whisper large-v3~\cite{radford2023robust} WER against target text, and speaker removal uses residual speech energy and duration, both with anchors $[1,0]$. Other edits have no Edit score and rely only on the MLLM judge.

\textit{A-Qual.}
Audio quality uses the change in Audiobox-Aesthetics PQ, $\mathrm{PQ}(\tilde A)-\mathrm{PQ}(A)$, with anchors $[-1,0]$, assigning 1 when quality is preserved or improved.

\textit{Keep.}
Video preservation uses DINOv2-base~\cite{oquab2024dinov2learningrobustvisual} patch similarity ($[0.45,0.88]$) over a kept region defined by dilated SAM3~\cite{carion2026sam} masks: outside edited objects, inside preserved subjects for background/scene edits, or the full frame for lip-sync; reframed or regenerated scenes score 0. Unedited video uses LPIPS~\cite{zhang2018unreasonableeffectivenessdeepfeatures} ($[0.1,0]$). Audio preservation uses LAION-CLAP similarity ($[0.90,0.995]$), transcript WER ($[1,0]$), and WavLM~\cite{chen2022wavlm} speaker similarity ($[0.60,0.86]$) for unchanged audio, retained words, and voices, respectively. 

\textit{Sync.}
Synchronization is measured by the absolute SyncNet~\cite{chung2016out} offset of the longest face track at 25\,fps, with anchors $[5,1]$ frames. Clips with pre-existing source desynchronization are excluded.

\myparagraph{LLM-as-a-Judge.}
Gemini 3.8 Flash~\cite{google2026gemini38flash} generates a per-sample checklist covering aspects not measured by conventional metrics, shared across methods. To reduce confirmation bias, the judge first describes each clip without the instructions and uses these descriptions as evidence. Separate calls judge visual items on muted clips and audio items on clips with sound. Each binary item requires supporting evidence and violation timestamps, passing only if satisfied throughout the clip; ambiguous answers fail.

\textit{IF.}
Typed items assess removal, addition, replacement, attributes, motion, and count/timing constraints for video, and sound edits, removal, voice attributes, and event constraints for audio. IF averages video and audio pass rates.

\textit{Pres.}
Items assess preservation of non-target visuals, each non-target sound source, and unintended content, sounds, and structural errors such as cuts or frozen/black frames. Pres averages the pass rates of these three groups.

\textit{V-Qual.}
Four items assess newly introduced blur, rendering artifacts, deformation, and boundary/temporal artifacts visible at normal playback speed. V-Qual is the fraction of defect-free items, evaluated only for re-rendered video.

\textit{Cons.}
Semantic consistency between edited audio and video, including implied consequences, and temporal alignment of sound and visual events are scored from 0 to 3 and averaged after normalization. Cons applies to samples with edited audio or joint edits.

\myparagraph{Modality-Specific Scores.}
Ablations report IF, Pres, and Keep separately for video (-V) and audio (-A). In Fig.~\ref{fig:motion_denosing}, V-Sim and A-Sim measure full-frame DINOv2 and LAION-CLAP similarities between the edited and source clips.

%% file: figures_supp/minimax_limit.tex
\begin{figure*}[t]
\centering
\begin{subfigure}{\textwidth}
    \centering
    \includegraphics[width=\linewidth]{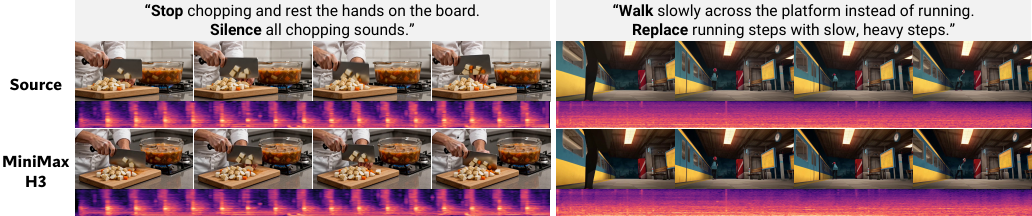}
    \caption{Source motion is retained.}
    \label{fig:minimax_motion}
\end{subfigure}
\vspace{-3.5mm}

\begin{subfigure}{\textwidth}
    \centering
    \includegraphics[width=\linewidth]{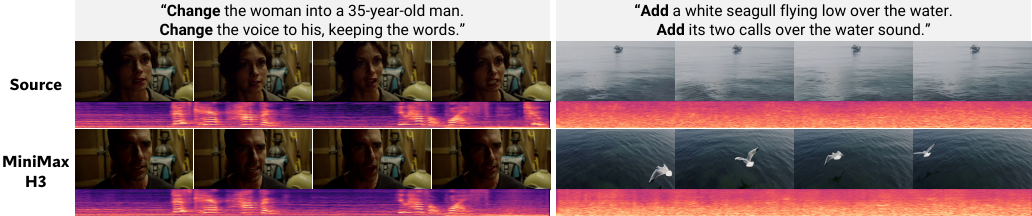}
    \caption{Audio is left unedited.}
    \label{fig:minimax_audio}
\end{subfigure}
\vspace{-3.5mm}

\begin{subfigure}{\textwidth}
    \centering
    \includegraphics[width=\linewidth]{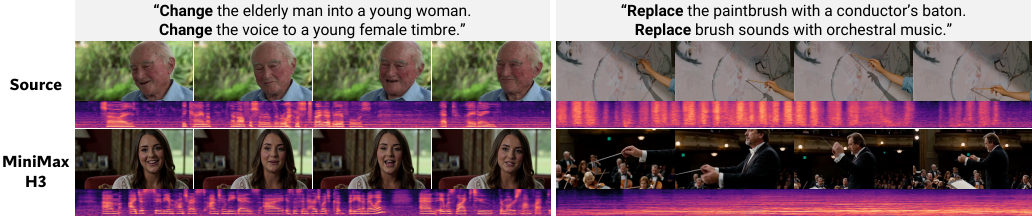}
    \caption{Regeneration instead of editing.}
    \label{fig:minimax_regen}
\end{subfigure}
\captionsetup{skip=4pt}
\caption{\textbf{Limitations of MiniMax H3.}}
\label{fig:minimax_limit}
\vspace{-2mm}
\end{figure*}

%% file: sections_supp/3_qualitative.tex
\section{Additional Qualitative Results}
\label{sup:qualitative}

\subsection{Limitations of MiniMax H3}
\label{sup:minimax_limitation}
As a baseline in Sec.~\ref{sec:main_results}, MiniMax H3 takes the original editing instruction and source clip as reference streams, but exhibits three common failure modes in joint editing.

\myparagraph{Source motion is retained.}
As shown in Fig.~\ref{fig:minimax_motion}, the model tends to reproduce the source motion and its associated sounds, even when the instruction explicitly requests a change. This may arise because noise-free reference tokens remain accessible throughout denoising, reinforcing the original motion patterns.

\myparagraph{Audio is left unedited.}
Fig.~\ref{fig:minimax_audio} illustrates how the model modifies visual content while leaving the soundtrack unchanged. The resulting audio follows the source rather than the edited visuals, leading to cross-modal inconsistencies.

\myparagraph{Regeneration instead of editing.}
When substantial changes are requested, the model may ignore the reference and generate a new clip primarily from the text instruction. As seen in Fig.~\ref{fig:minimax_regen}, this can alter the background, framing, and camera viewpoint that should otherwise remain intact.

\input{tables/per_task}
\subsection{Per-Task Visualization}
\label{sup:per_task_vis}
\input{figures_supp/per_task_vis}
Figs.~\ref{fig:per_task_a} and~\ref{fig:per_task_b} present one representative AVANT result for each of the 16 editing tasks.
\input{tables/planner_acc}

%% file: tables/per_task.tex
\begin{table*}[t]
\centering
\caption{\textbf{Per-task results of AVANT on AVANT-Bench.} ``--'' marks tasks where the metric is not applicable.}
\vspace{-2mm}
\label{tab:per_task}
\footnotesize
\renewcommand\arraystretch{0.95}
\setlength{\tabcolsep}{2pt}
\begin{tabularx}{\textwidth}{@{}l|*{5}{>{\hsize=0.9214\hsize\centering\arraybackslash}X}|*{2}{>{\hsize=1.33\hsize\centering\arraybackslash}X}>{\hsize=0.9214\hsize\centering\arraybackslash}X|>{\hsize=1.11\hsize\centering\arraybackslash}X>{\hsize=1.131\hsize\centering\arraybackslash}X>{\hsize=0.963\hsize\centering\arraybackslash}X*{5}{>{\hsize=0.9214\hsize\centering\arraybackslash}X}@{}}
\toprule
\multirow{3}{*}[-\dimexpr\aboverulesep+\belowrulesep+\cmidrulewidth\relax]{\textbf{Metric}} & \multicolumn{5}{c|}{\textbf{Video-only}} & \multicolumn{3}{c|}{\textbf{Audio-only}} & \multicolumn{8}{c}{\textbf{Joint Audio-Video}} \\
\cmidrule(lr){2-6} \cmidrule(lr){7-9} \cmidrule(lr){10-17}
& & & \multicolumn{3}{c|}{Silent Object} & \multicolumn{2}{c}{Off-screen Sound} & & & & & \multicolumn{2}{c}{Speaker} & \multicolumn{3}{c}{Sound Source} \\
\cmidrule(lr){4-6} \cmidrule(lr){7-8} \cmidrule(lr){13-14} \cmidrule(lr){15-17}
& Style & Bkg. & Add & Rem. & Rep. & Add & Rem. & VC & Speech & Motion & Scene & ID & App. & Add & Rem. & Rep. \\
\midrule
Edit & 0.689 & 0.916 & 0.692 & -- & 0.771 & -- & -- & -- & 0.891 & -- & 0.781 & 0.945 & 0.705 & 0.600 & 0.838 & 0.686 \\
A-Qual & -- & -- & -- & -- & -- & 0.720 & 0.652 & 0.893 & 0.744 & 0.765 & 0.574 & 0.939 & 0.808 & 0.870 & 0.903 & 0.722 \\
Keep & 0.981 & 0.967 & 0.920 & 0.703 & 0.769 & 0.979 & 1.000 & 0.982 & 0.958 & 0.382 & 0.871 & 0.903 & 0.855 & 0.809 & 0.641 & 0.721 \\
Sync & -- & -- & -- & -- & -- & -- & -- & -- & 0.912 & -- & -- & 0.947 & 0.946 & 0.947 & -- & -- \\
\midrule
IF & 0.667 & 1.000 & 0.938 & 1.000 & 0.929 & 0.700 & 0.400 & 0.643 & -- & 0.500 & 0.807 & 0.846 & 1.000 & 0.826 & 0.850 & 0.737 \\
Pres & 0.881 & 0.894 & 0.876 & 0.907 & 0.882 & 0.913 & 0.868 & 0.879 & 0.807 & 0.747 & 0.841 & 0.864 & 0.855 & 0.843 & 0.679 & 0.845 \\
Cons & -- & -- & -- & -- & -- & 0.700 & 1.000 & 1.000 & 0.957 & 0.750 & 0.841 & 0.970 & 1.000 & 0.837 & 0.704 & 0.842 \\
V-Qual & 0.875 & 0.981 & 0.984 & 1.000 & 0.893 & -- & -- & -- & 0.935 & 0.762 & 0.917 & 0.989 & 1.000 & 0.989 & 0.843 & 0.921 \\
\bottomrule
\end{tabularx}
\end{table*}

%% file: figures_supp/per_task_vis.tex
\begin{figure*}[t]
\centering
\includegraphics[width=\linewidth]{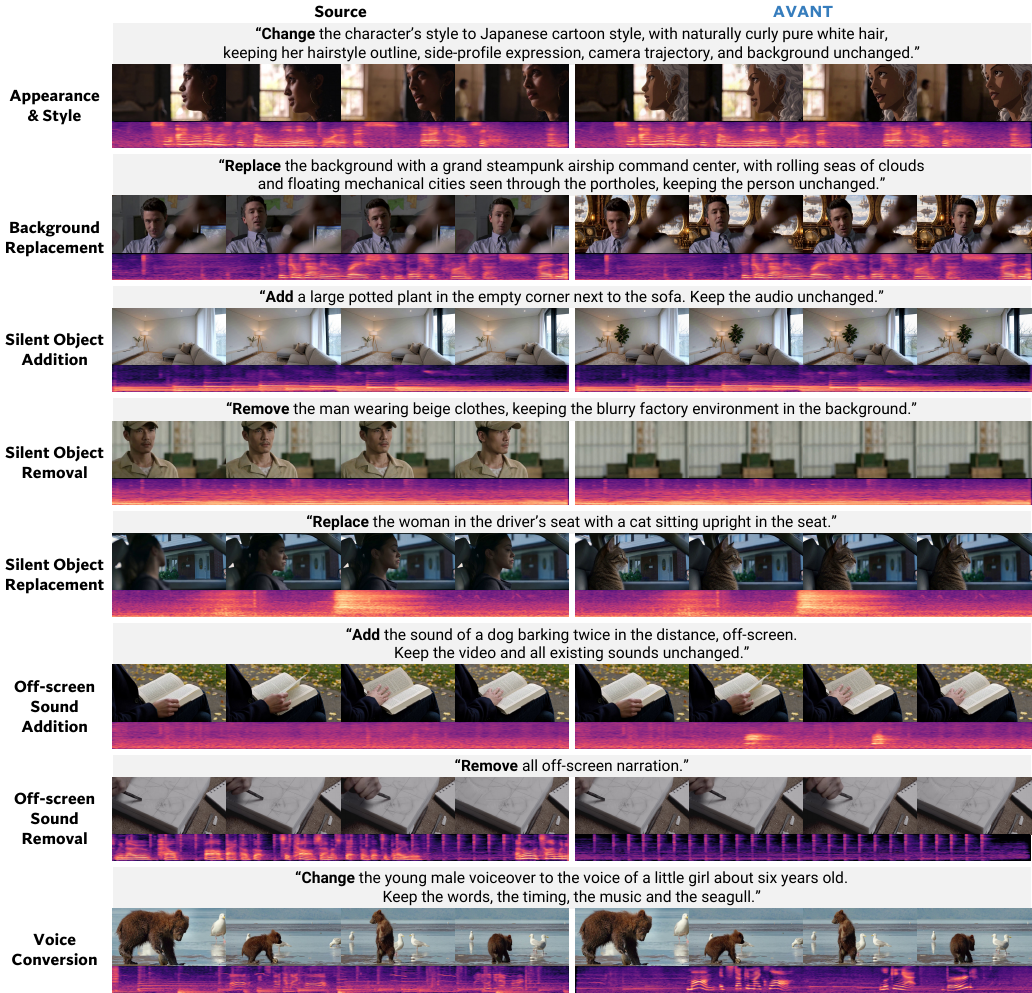}
\caption{\textbf{Per-task visualization of video-only and audio-only editing.}}
\label{fig:per_task_a}
\vspace{-2mm}
\end{figure*}

\begin{figure*}[t]
\centering
\includegraphics[width=\linewidth]{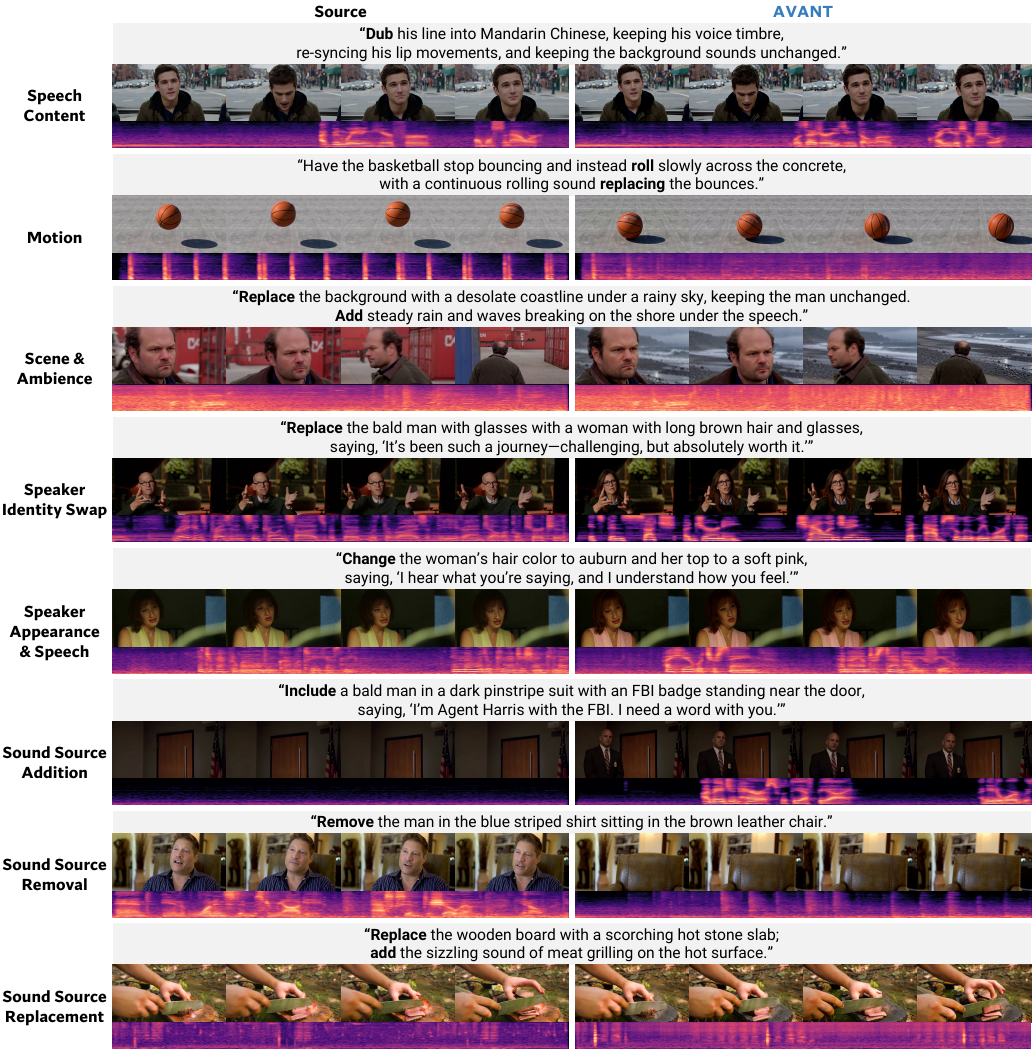}
\caption{\textbf{Per-task visualization of joint audio-video editing.}}
\label{fig:per_task_b}
\vspace{-2mm}
\end{figure*}

%% file: tables/planner_acc.tex
\begin{table}[t]
\centering
\caption{\textbf{Task classification accuracy (\%) of the planner.} For every clip of AVANT-Bench, the task assigned by the planner is compared with the ground-truth label.}
\vspace{-2mm}
\label{tab:planner_acc}
\small
\begin{tabular*}{\linewidth}{@{\extracolsep{\fill}}lc@{}}
\toprule
\textbf{Task} & \textbf{Accuracy} \\
\midrule
\multicolumn{2}{@{}l}{\textit{Video-only}} \\
\quad Appearance \& Style          & 100.0 \\
\quad Background Replacement       & 100.0 \\
\quad Silent Object Addition       & 100.0 \\
\quad Silent Object Removal        & 100.0 \\
\quad Silent Object Replacement    & 93.3 \\
\midrule
\multicolumn{2}{@{}l}{\textit{Audio-only}} \\
\quad Off-screen Sound Addition    & 100.0 \\
\quad Off-screen Sound Removal     & 100.0 \\
\quad Voice Conversion             & 100.0 \\
\midrule
\multicolumn{2}{@{}l}{\textit{Joint AV}} \\
\quad Speech Content               & 100.0 \\
\quad Motion                       & 85.0 \\
\quad Scene \& Ambience            & 100.0 \\
\quad Speaker Identity Swap        & 100.0 \\
\quad Speaker Appearance \& Speech & 70.0 \\
\quad Sound Source Addition        & 95.0 \\
\quad Sound Source Removal         & 100.0 \\
\quad Sound Source Replacement     & 70.0 \\
\bottomrule
\end{tabular*}
\vspace{-4mm}
\end{table}

%% file: sections_supp/4_quantitative.tex
\section{Additional Quantitative Results}
\label{sup:quantitative}

\subsection{Per-Task Results}
\label{sup:per_task}
Table~\ref{tab:per_task} breaks each metric down by task, grouped into the three task categories of Table~\ref{tab:task_taxonomy}.

\subsection{Evaluation on JAVEdit}
\label{sup:javedit}
JAVEditBench~\cite{chen2026javedit} comprises 150 clips across five categories: subject editing, background editing, subject removal, subject addition, and speech editing. We follow the official evaluation protocol and report all six metrics. Three are computed using specialized models, with V-Qual measured by the Video Training Suitability Score (VTSS) from Koala-36M~\cite{wang2025koala}, A-Qual by the mean opinion score (MOS) predicted by UTMOSv2~\cite{baba2024utmosv2}, and AV-Sync by the SyncNet confidence from LatentSync~\cite{li2024latentsync}. The remaining three are scored on a 1--5 scale by Qwen3-Omni-30B-A3B-Thinking~\cite{xu2025qwen3omnitechnicalreport}. Instruction compliance (IC) and video fidelity (V-Fidelity) are evaluated using the source video, edited video, and instruction under category-specific rubrics, while overall audio-visual quality (AV-Quality) is assessed using only the edited video. We retain the official judge prompts, decoding settings, and score parsing, and average each metric over its valid samples, excluding invalid ones as specified by the official implementation. Since SyncNet expects 25-fps video, we resample the 24-fps outputs of AVANT and MiniMax H3 to 25\,fps for AV-Sync evaluation, preserving the original duration and audio.

\subsection{Inference Efficiency and API Cost}
\label{sup:runtime}

\myparagraph{Runtime Analysis.}
We measure wall-clock time per clip on AVANT-Bench, with an average clip length of 5.3\,s, using a single NVIDIA B300 GPU for local models.
A full edit takes 11.7\,min on average and 9.7\,min at the median.
MiniMax H3 dominates runtime, accounting for 88\% of the total and averaging 10.8\,min per invocation with 50 denoising steps.
In contrast, agent planning, perception, and tool preparation together take about 1.3\,min per clip.
Sound addition and removal edits bypass MiniMax H3 and finish in 1.5\,min on average, whereas joint AV edits take 14.7\,min.
Generation time increases sharply with clip length, from a median of 8.0\,min for 5\,s clips to 23\,min for 9--10\,s clips.

\myparagraph{API Cost.}
Only the planner and first-frame editor use hosted APIs. All other components run locally.
GPT-6.1-sol costs \$0.047 per clip for planning and prompt generation.
GPT-Image-2.5 costs \$0.054 per edit and is invoked for 71\% of clips, averaging \$0.040 per clip.
The total API cost is approximately \$0.09 per clip, or \$23 for all 265 AVANT-Bench clips, excluding local GPU costs.

\subsection{Task Classification Accuracy}
\label{sup:planner_acc}
Table~\ref{tab:planner_acc} compares the task assigned by the planner with the ground-truth label of each clip.

%% file: sections_supp/5_ablation.tex
\section{Additional Ablation Study}
\label{sup:ablation}

\subsection{Audio Reweighting in Region Decoupling}
\input{tables/decoupling_beta}
\label{sup:reweight}
We vary the factor $\beta$ on $A_t\times(V_r\cup A_r)$ while decoupling the editing region $V_t^R$ during early denoising. As shown in Table~\ref{tab:decoupling_beta}, attention control substantially improves IF-A over No Control. However, IF-A decreases as $\beta$ approaches $1$, since stronger reference attention tends to preserve the original motion-related sounds even when the corresponding motion is removed from the edited video. We therefore adopt $\beta=0.25$ as the final setting.

%% file: tables/decoupling_beta.tex
\begin{table}[t]
\centering
\caption{\textbf{Audio reweighting factor $\beta$ in region decoupling.}}
\vspace{-2mm}
\label{tab:decoupling_beta}
\small
\setlength{\tabcolsep}{4pt}
\begin{tabularx}{\linewidth}{@{}l*{3}{>{\centering\arraybackslash}X}@{}}
\toprule
\textbf{Setting}
& \textbf{IF-A}
& \textbf{Pres-A}
& \textbf{A-Qual} \\
\midrule
No Control   & 0.139 & 1.000 & 0.883 \\
$\beta=0$    & 0.489 & 0.722 & 0.884\\
$\beta=0.25$ & 0.594 & 0.778 & 0.888 \\
$\beta=0.5$  & 0.529 & 0.789 & 0.878 \\
$\beta=1$    & 0.478 & 0.656 & 0.874 \\
\bottomrule
\end{tabularx}
\vspace{-4mm}
\end{table}

%% file: sections_supp/6_user_study.tex
\section{User Study Details}
\label{sup:user_study}

\subsection{Sampling}
\label{sup:user_sampling}
For the user study, we sample 66 source clips from AVANT-Bench and include the corresponding outputs from AVANT, MiniMax H3, and AVI-Edit. The sample covers all 16 tasks, with 6 audio-only clips at 2 per task, 12 video-only clips at 2--3 per task, and 48 joint audio-video clips at 6 per task, emphasizing joint audio-video editing.

\subsection{Annotation Protocol}
\label{sup:user_protocol}
Volunteers evaluate the source and edited videos side by side, along with the editing instruction and checklist questions. Method identities are hidden, and results are presented in randomized order. Assignments are balanced across volunteers to ensure that every result is independently evaluated by three volunteers.

\subsection{Checklist and Scoring}
\label{sup:check_list}

\definecolor{checkback}{HTML}{EDF4FB}
\definecolor{checkframe}{HTML}{A8C8E4}
\providecommand{\pcirc}{\raisebox{0.1ex}{\scalebox{0.7}{$\bigcirc$}}}
\providecommand{\pmarkline}[1]{\par\setbox0=\hbox{#1\ }\hangindent=\wd0\relax\hangafter=1\relax\noindent\box0\relax}
\providecommand{\pck}{\pmarkline{[~]}}
\providecommand{\prd}{\pmarkline{\pcirc}}
\tcbset{checkbox/.style={promptbox, colback=checkback, colframe=checkframe, before skip=4pt, after skip=4pt,
                          left=4pt, right=4pt, top=3pt, bottom=3pt,
                          before upper={\fontfamily{lmtt}\footnotesize\raggedright\setlength{\parindent}{0pt}\frenchspacing}}}
Each result is evaluated using four questions adapted from the per-sample checklist of the MLLM judge. Only ``yes'' passes a yes/no question, while ``no'' and ``unclear'' fail. Scores are averaged across three volunteers per result and then across applicable results for each method.

\myparagraph{Success.}
Q1 assesses the requested audio edit for audio-only tasks and the video edit for all other tasks. Success $=q_1$, where $q_1$ indicates whether Q1 passes.
\begin{tcolorbox}[checkbox]
\pnote{\# drafted per clip from the instruction, such as}\par
Is a white seagull, matching the instruction's description, added to the edited clip?\par
\pcirc\ yes\quad\pcirc\ no\quad\pcirc\ unclear
\end{tcolorbox}

\myparagraph{Fidelity.}
Q2 assesses preservation of non-target visual or audio content, while H1--H3 check for unintended changes. Fidelity $=\tfrac{1}{2}\big(q_2+\tfrac{1}{3}\sum_{k=1}^{3}h_k\big)$, where $q_2$ and $h_k$ indicate whether Q2 and H$k$ pass.
\begin{tcolorbox}[checkbox]
Apart from the requested change, is everything else in the picture still there and unchanged?\par
\pnote{\# audio-only, Speech Content: Is the original sound still there, unchanged: \pbl{}non-target sound\pbr{}?}\par
\pcirc\ yes\quad\pcirc\ no\quad\pcirc\ unclear\par
Tick each box that applies:
\pck H1 new picture content that was not asked for
\pck H2 new sound that was not asked for
\pck H3 shot cut, frozen or black frames, or a repeated segment
\end{tcolorbox}

\myparagraph{Cleanness.}
Q3 assesses visible artifacts using four V-Qual defect items. Cleanness $=\tfrac{1}{4}\sum_{k=1}^{4}v_k$, where $v_k$ indicates whether VQ$k$ passes.
\begin{tcolorbox}[checkbox]
Tick each defect that is new or worse than the source:
\pck VQ1 blur or softness
\pck VQ2 smearing, mushy textures, noise, banding, colour or exposure jumps
\pck VQ3 warped or melted faces, hands, outlines or text
\pck VQ4 ghosts, seams, flicker, texture popping or brightness pulsing
\end{tcolorbox}

\myparagraph{Auxiliary Questions.}
Q4 rates the property measured by the main conventional metric on a three-level scale. Speech Content replaces Q1 with an audio-visual consistency rating because instruction following is measured by WER; audio-only tasks similarly replace Q3 because their visuals remain unchanged. These auxiliary ratings are excluded from the three scores and used only to compare human judgments with automatic metrics.
\begin{tcolorbox}[checkbox]
\pnote{\# for CLIP-dir}\par
Does the picture change the way the instruction asks?
\prd clearly yes
\prd partly or weakly
\prd no, or the wrong direction
\end{tcolorbox}
\begin{tcolorbox}[checkbox]
Does the edited sound match the edited picture?
\prd 3 every sound fits, including implied consequences
\prd 2 mostly fits, with one subtle mismatch
\prd 1 some sounds were not updated, or a removed object is still heard
\prd 0 sound and picture clearly contradict
\end{tcolorbox}

%% file: sections_supp/7_limitations.tex
\section{Limitations and Future Directions}
\label{sup:limitation}

\subsection{Failure Cases}
\label{sup:failure}
\input{figures_supp/failure}
Fig.~\ref{fig:failure} illustrates three typical failure cases of AVANT. First, substantial texture changes, such as painterly styles, may fade over time. The output initially follows the edited first frame but gradually reverts to the source appearance (Fig.~\ref{fig:failure_fade}). Second, Region Decoupling allows the edited region to deviate from the source motion but cannot precisely control the resulting motion. In Fig.~\ref{fig:failure_motion}, the dog stops rolling on the grass but walks instead of running. Third, sound removal is limited by source separation quality. When the target sound overlaps with background music, SAM Audio may fail to isolate it completely, leaving parts of the saxophone sound audible after removal (Fig.~\ref{fig:failure_sound}).

\subsection{Future Directions}
\label{sup:future}

\myparagraph{Beyond a Single Backbone.}
AVANT relies on MiniMax H3 for full-clip regeneration, inheriting its computational cost and minimum duration of 4 seconds. Since our attention control operates on reference-token attention, it could potentially transfer to other joint audio-video generators.

\myparagraph{Adaptive Attention Control.}
AVANT currently uses fixed task-specific settings for denoising windows, reference weights, and region masks. Our ablations reveal trade-offs between instruction following and preservation, motivating sample-adaptive control. Future work could explore adaptive strategies that adjust these settings based on the input content and editing requirements, potentially guided by feedback from generated results.

\myparagraph{Finer-Grained Audio Editing.}
Our audio-only pipeline focuses on sound addition and removal using specialized audio models. Future advances in audio editing could enable more precise manipulation of overlapping sound sources and support finer-grained operations.

%% file: figures_supp/failure.tex
\begin{figure}[t]
\centering
\begin{subfigure}{\linewidth}
    \centering
    \includegraphics[width=\linewidth]{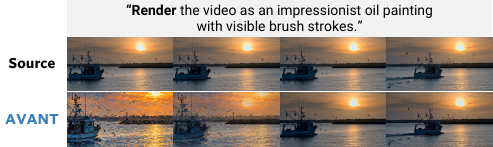}
    \caption{The edit gradually fades away.}
    \label{fig:failure_fade}
\end{subfigure}
\vspace{-2mm}

\begin{subfigure}{\linewidth}
    \centering
    \includegraphics[width=\linewidth]{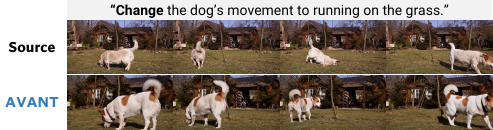}
    \caption{The motion is edited, but imprecisely.}
    \label{fig:failure_motion}
\end{subfigure}
\vspace{-2mm}

\begin{subfigure}{\linewidth}
    \centering
    \includegraphics[width=\linewidth]{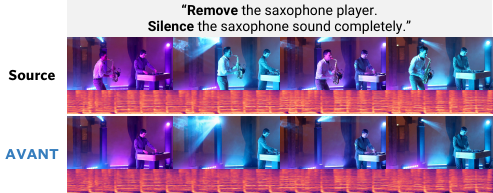}
    \caption{The sound is not fully edited.}
    \label{fig:failure_sound}
\end{subfigure}
\caption{\textbf{Failure cases of AVANT.}}
\label{fig:failure}
\vspace{-2mm}
\end{figure}